\PassOptionsToPackage{dvipsnames,table}{xcolor}
\documentclass[10pt,onecolumn,a4paper]{article}
\usepackage[top=2.05cm,bottom=2.15cm,left=2.3cm,right=2.3cm]{geometry}
\usepackage[T1]{fontenc}
\usepackage{setspace,fancyhdr}
\usepackage[most]{tcolorbox}
\usepackage{amsmath,amssymb,amsthm}
\usepackage{newpxtext,newpxmath}
\usepackage{bm}
\usepackage{graphicx,booktabs,array,longtable,tabularx}
\usepackage[dvipsnames,table]{xcolor}
\definecolor{highlightblue}{HTML}{DEE4F4}
\usepackage{wrapfig,placeins}
\usepackage{enumitem}
\usepackage[numbers,sort&compress]{natbib}
\usepackage{microtype}
\usepackage[font=small,labelfont=bf,hypcap=false]{caption}
\usepackage{titlesec}
\usepackage[colorlinks=true,allcolors=MidnightBlue]{hyperref}
\definecolor{ink}{HTML}{14243D}
\definecolor{accent}{HTML}{0052D9}
\definecolor{metabg}{HTML}{0052D9}
\definecolor{metafg}{HTML}{1C2B33}
\definecolor{yaleblue}{HTML}{00356B}
\titleformat{\section}{\large\bfseries}{\thesection}{.55em}{}
\titleformat{\subsection}{\normalsize\bfseries}{\thesubsection}{.5em}{}
\titleformat{\subsubsection}{\normalsize\itshape\bfseries}{\thesubsubsection}{.45em}{}
\titlespacing*{\section}{0pt}{10pt plus 2pt minus 1pt}{4pt}
\titlespacing*{\subsection}{0pt}{7pt plus 1pt minus 1pt}{3pt}
\titlespacing*{\subsubsection}{0pt}{5pt plus 1pt minus 1pt}{2pt}
\setlist{nosep,leftmargin=1.2em}
\newcommand{\para}[1]{\par\smallskip\noindent\textbf{#1}\ }

\newtcolorbox{takeaway}[1][]{enhanced,colback=metabg!6,colframe=MidnightBlue!50,boxrule=0.75pt,arc=5pt,left=3mm,right=3mm,top=2mm,bottom=2mm,before skip=6pt,after skip=6pt,fontupper=\small,#1}

\definecolor{outlineaccent}{HTML}{A66A16}
\definecolor{outlinebackground}{HTML}{FFF9EC}
\newtcolorbox{writingoutline}[1][]{%
  enhanced,breakable,
  title={Writing outline},
  colback=outlinebackground,colframe=outlineaccent!55,
  colbacktitle=outlineaccent!12,coltitle=ink,
  fonttitle=\bfseries,fontupper=\small,
  boxrule=0.5pt,borderline west={2pt}{0pt}{outlineaccent},arc=2pt,
  left=3mm,right=3mm,top=2mm,bottom=2mm,
  before skip=0pt,after skip=12pt,#1
}
\newlist{outlineitems}{enumerate}{2}
\setlist[outlineitems,1]{%
  label=\textcolor{outlineaccent}{\arabic*.},leftmargin=1.8em,
  itemsep=5pt,topsep=2pt,parsep=0pt
}
\setlist[outlineitems,2]{%
  label=\textcolor{outlineaccent}{\alph*)},leftmargin=1.8em,
  itemsep=3pt,topsep=3pt,parsep=0pt
}

\usepackage{etoolbox,hyphenat}
\ifdefined\pdfminorversion\pdfminorversion=7\fi
\fancypagestyle{firstheader}{%
  \fancyhf{}%
  \fancyhead[L]{%
    \raisebox{3pt}[\dimexpr\height+3pt\relax][0pt]{\includegraphics[height=0.62cm]{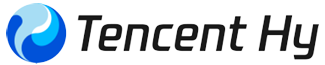}}%
    \hspace{1.4em}%
    \raisebox{2.5pt}[\dimexpr\height+2.5pt\relax][0pt]{\includegraphics[height=0.66cm]{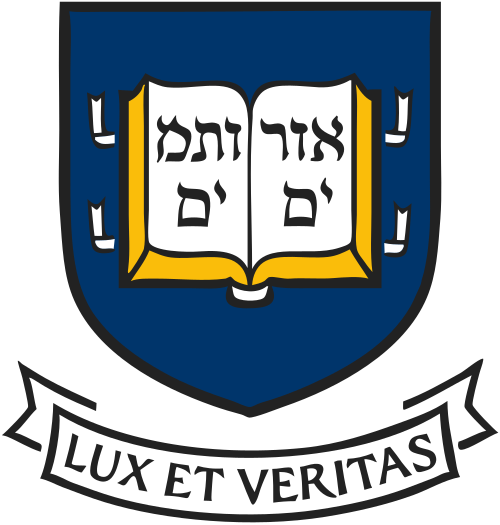}}%
    \hspace{0.42em}%
    \raisebox{8.5pt}{\textcolor{yaleblue}{\fontsize{10.5}{12}\selectfont\bfseries Yale University}}%
  }%
  \fancyhead[R]{\raisebox{8.5pt}{\textcolor{black!65}{\small\PaperDate}}}%
  \fancyfoot[C]{\thepage}%
}
\newcommand{\blfootnote}[1]{%
  \begingroup
  \renewcommand\thefootnote{}%
  \footnote{#1}%
  \addtocounter{footnote}{-1}%
  \endgroup
}
\DeclareTextFontCommand{\CoverBold}{\bfseries}
\newcommand{\ResourceLink}[2]{\href{#1}{#2}}
\newcommand{\makepapertitle}{%
  \thispagestyle{firstheader}%
  \begingroup
  \setlength{\parindent}{0pt}%
  \setlength{\parskip}{0pt}%
  \vspace*{0.15cm}%
  {\centering\nohyphens
    {\setstretch{1.22}\LARGE\bfseries\PaperTitle\par}%
    \vskip 0.45cm
    {\normalsize\AuthorNames\par}%
    \ifdefempty{\Affiliations}{}{%
      \vskip 0.22cm
      {\small\bfseries\Affiliations\par}}%
    \ifdefempty{\ContributionNames}{}{%
      \vskip 0.12cm
      {\footnotesize\ContributionNames\par}}%
    \ifboolexpr{not test {\ifdefempty{\ProjectPageURL}} or not test {\ifdefempty{\CodeRepositoryURL}} or not test {\ifdefempty{\ModelWeightsURL}}}{%
      \vskip 0.22cm
      {\small\color{accent}%
        \ifdefempty{\ProjectPageURL}{}{%
          \ResourceLink{\ProjectPageURL}{\raisebox{-0.15ex}{%
            \includegraphics[height=1.1em]{assets/website-icon.pdf}}%
            \hspace{0.4em}Project Page}\qquad}%
        \ifdefempty{\CodeRepositoryURL}{}{%
          \ResourceLink{\CodeRepositoryURL}{\raisebox{-0.15ex}{%
            \includegraphics[height=1.1em]{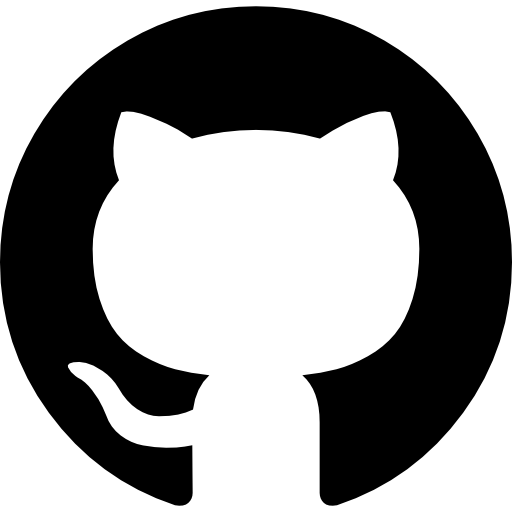}}%
            \hspace{0.4em}Code Repository}\qquad}%
        \ifdefempty{\ModelWeightsURL}{}{%
          \ResourceLink{\ModelWeightsURL}{\raisebox{-0.15ex}{%
            \includegraphics[height=1.1em]{assets/hf-logo.png}}%
            \hspace{0.4em}Model Weights}}%
        \par}}{}%
  }%
  \ifdefempty{\PaperAbstract}{}{%
    \vskip 0.42cm
    {\centering\normalsize\bfseries Abstract\par}%
    \vskip 0.22cm
    \begin{list}{}{\leftmargin=0.85cm \rightmargin=0.85cm \topsep=0pt \partopsep=0pt \parsep=0pt}
      \item\relax\small\setstretch{1.06}\PaperAbstract
    \end{list}%
  }%
  \ifdefempty{\OverviewFigure}{}{%
    \vskip 0.45cm
    {\centering\includegraphics[width=\linewidth,height=0.5\linewidth,
      keepaspectratio]{\OverviewFigure}\par}
    \vspace{1mm}
    {\captionsetup{singlelinecheck=false,labelsep=colon,font=small,labelfont=bf}%
      \captionof{figure}{\OverviewCaption}\label{fig:overview}\par}
  }%
  \endgroup
  \ifcsvoid{TitlePageFigure}{}{%
    \vspace{0.55cm}
    {\centering\includegraphics[width=\linewidth]{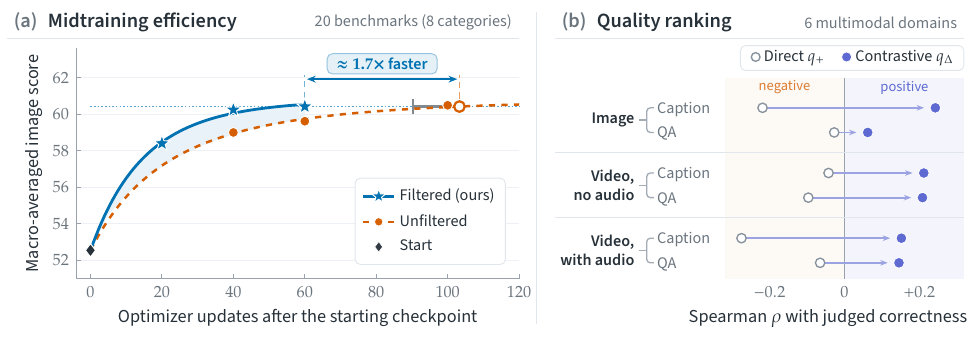}\par}
    \vspace{1mm}
    {\captionsetup{singlelinecheck=false,labelsep=colon,font=small,labelfont=bf}%
      \captionof{figure}{\TitlePageCaption}\par}
    \vspace*{\fill}}
  \ifdefempty{\ContactEmails}{}{%
    \blfootnote{\footnotesize $^{\dagger}$Correspondence to \ContactEmails.}}
  \clearpage
}

\newtheorem{lemma}{Lemma}

\definecolor{filteredarm}{HTML}{0072B2}
\colorlet{grouprow}{black!5}
\colorlet{refcol}{black!55}%
\newcommand{\sbarcm}{0.75}%
\makeatletter
\newcommand{\sbarpad}{0pt}
\newcommand{\slen}[1]{\fpeval{round(ln(1+abs(#1))/ln(10)*\sbarcm,4)}cm}
\newcommand{\sbar}[2][100]{%
  \makebox[0.36cm][r]{\ifdim#2pt<\z@\textcolor{refcol!#1}{\rule[-.15ex]{\slen{#2}}{1.55ex}}\fi}%
  {\color{black!40}\vrule width .4pt height \dimexpr\ht\@arstrutbox+\sbarpad\relax depth \dimexpr\dp\@arstrutbox+\sbarpad\relax}%
  \makebox[0.8cm][l]{\ifdim#2pt>\z@\textcolor{filteredarm!#1}{\rule[-.15ex]{\slen{#2}}{1.55ex}}\fi}}
\makeatother
\newcommand{\hiunf}[2]{\ifdim#1pt<0pt\textbf{#2}\else#2\fi}
\newcommand{\hifil}[2]{\ifdim#1pt>0pt\textbf{#2}\else#2\fi}
\newlength{\scorew}
\newlength{\guidefoot}
\newsavebox{\scorebox}
\newcommand{\catshift}{1em}
\newcommand{\guidegap}{0.55em}
\newcommand{\catpad}{0.3ex}
\colorlet{guidecol}{black!35}
\makeatletter
\newcommand{\guide}[1]{\llap{\rlap{\textcolor{guidecol}{#1}}\kern\dimexpr\scorew+\guidegap\relax}}
\newcommand{\meannum}[1]{#1\kern\catshift}
\newcommand{\catstrut}{\rule[-\dimexpr\dp\@arstrutbox+\catpad\relax]{0pt}{\dimexpr\ht\@arstrutbox+\dp\@arstrutbox+\catpad+\catpad\relax}}
\newcommand{\catnum}[1]{\meannum{#1}\guide{\rule[-\dimexpr\dp\@arstrutbox+\catpad\relax]{.4pt}{\dimexpr\dp\@arstrutbox+\catpad-.3ex\relax}}}
\newcommand{\midnum}[1]{#1\guide{\rule[-\dp\@arstrutbox]{.4pt}{\dimexpr\ht\@arstrutbox+\dp\@arstrutbox\relax}}}
\newcommand{\lastnum}[1]{\sbox{\scorebox}{#1}\usebox{\scorebox}%
  \setlength{\guidefoot}{\dimexpr\scorew+\guidegap-\wd\scorebox-.4pt-.15em\relax}%
  \guide{\rule[.5ex]{.4pt}{\dimexpr\ht\@arstrutbox-.5ex\relax}\rule[.5ex]{\guidefoot}{.4pt}}}
\makeatother
\newcommand{\catrow}[8]{\rowcolor{grouprow}\itshape #1\catstrut & \textcolor{refcol}{\catnum{#2}} & \catnum{\hiunf{#7}{#3}} & \catnum{\hifil{#7}{#4}} & \catnum{\hiunf{#8}{#5}} & \catnum{\hifil{#8}{#6}} & \def\sbarpad{\catpad}\sbar{#7} & \def\sbarpad{\catpad}\sbar{#8} \\}
\newcommand{\benchcells}[9]{\quad\texttt{#2} & \textcolor{refcol}{#1{#3}} & #1{\hiunf{#8}{#4}} & #1{\hifil{#8}{#5}} & #1{\hiunf{#9}{#6}} & #1{\hifil{#9}{#7}} & \sbar[55]{#8} & \sbar[55]{#9} \\}
\newcommand{\benchrow}{\benchcells\midnum}
\newcommand{\lastbenchrow}{\benchcells\lastnum}

\newcommand{\PaperTitle}{Contrastive Influence Score for Improving Midtraining on Multimodal Understanding}
\newcommand{\AuthorNames}{Siyu~Chen$^{1,2,\dagger}$, James$^{1}$, Auden$^{1}$, Steveyves$^{1}$, Yonglong~Tian$^{1}$}
\newcommand{\PaperDate}{November 2026}

\newif\ifshowwritingoutline
\showwritingoutlinefalse

\newcommand{\Affiliations}{$^{1}$Foundation Model Department, Tencent\qquad $^{2}$Yale University}
\newcommand{\ContributionNames}{$^{\dagger}$Corresponding author.}
\newcommand{\ContactEmails}{Siyu~Chen (\href{mailto:siyu.chen.sc3226@yale.edu}{\texttt{siyu.chen.sc3226@yale.edu}})}
\newcommand{\PaperAbstract}{Multimodal midtraining extends a pretrained checkpoint with further image, video and audio data. Filtering this data for quality builds stronger multimodal understanding at lower cost. Influence-based selection ranks training samples by how closely their gradients align with a reference gradient on high-quality held-out evaluation data, predicting which samples lower evaluation loss. Applying this approach to multimodal midtraining raises two challenges. First, a standard reference gradient is heavily biased by side information unrelated to sample quality. For example, in image question-answering, the image background, prompt and formatting can dominate the gradient. Scores against it therefore favour samples matching the evaluation data's media or format, regardless of their quality. Second, influence scores sit at different levels across task categories. Ranking all samples together creates severe category imbalance and sharply changes the data composition. We address both challenges with a \textbf{contrastive influence score} and \textbf{bucketed filtering}. For each held-out evaluation sample, we construct a corrupted version with the same media and format. The contrastive influence score uses the difference between the original and corrupted gradients as its reference gradient, cancelling the bias from side information. We further show that this contrastive reference gradient is an exact multiple of the Group Relative Policy Optimization (GRPO) gradient on two-answer groups, so scoring by it favours training samples that imitate a GRPO update. Bucketed filtering treats each task category as a bucket, ranks samples inside each bucket alone, and keeps the same share of each bucket's tokens to preserve the data composition. Together, the two techniques substantially raise the correlation between the influence score and the judged quality of training samples. We apply this filter to the image data when midtraining the mixture-of-experts model MM-35B-A3B. On 20 image benchmarks, filtered midtraining achieves about a \textbf{$1.7\times$ speedup} over unfiltered training. On the dense model MM-8B, keeping only the top half and top quarter lowers image benchmark perplexity by about 4\% and 9\%, respectively.}
\newcommand{\OverviewFigure}{} %
\newcommand{\OverviewCaption}{}
\newcommand{\TitlePageFigure}{figures/teaser.pdf}
\newcommand{\TitlePageCaption}{Contrastive influence scoring accelerates multimodal midtraining and improves quality ranking. (a) Filtering image data with our contrastive influence score raises our model's macro-averaged score across 8 image-benchmark categories (20 benchmarks) at every measured optimizer update. A power-law fit to unfiltered training (dashed) needs about $1.7\times$ as many updates to match the filtered 60-update score (open circle; grey bar shows the range across fitted curves, \S\ref{sec:efficiency}). (b) Scoring training samples against a direct reference gradient ($q_+$) correlates negatively with judge ratings of sample correctness across all six multimodal domains. Subtracting a corrupted-answer gradient ($q_\Delta = q_+ - q_-$) flips the correlation positive in every domain (\S\ref{sec:contrast}).\label{fig:teaser}}
\newcommand{\ProjectPageURL}{}
\newcommand{\CodeRepositoryURL}{https://github.com/FFishy-git/hy_influence_VLM}
\newcommand{\ModelWeightsURL}{}

\title{\PaperTitle}
\author{\AuthorNames}
\date{\PaperDate}
\hypersetup{pdftitle={Contrastive Influence Score for Improving Midtraining on Multimodal Understanding},pdfauthor={Siyu Chen, James, Auden, Steveyves, Yonglong Tian}}

\begin{document}
\makepapertitle

\section{Introduction}

Large multimodal models are trained in several stages that together read more than a trillion tokens of text, image, video and audio data~\citep{wang2024qwen2vl,xu2025qwen25omni,kimi2025kimivl}. Several recipes add a shorter stage on high-quality multimodal data after the main pretraining~\citep{li2024llavaonevision,kimi2025kimivl}. In Kimi-VL, this stage cools the model down on high-quality data to raise both language and multimodal abilities~\citep{kimi2025kimivl}. In LLaVA-OneVision, it adds specific knowledge and skills at low compute cost using detailed image descriptions, documents and OCR data~\citep{li2024llavaonevision}.
This work studies this short stage, which we call \emph{midtraining}. We aim to make it more efficient in a principled way and to strengthen the model's grounding, GUI, visual understanding and perception abilities.

The training cost grows with the number of model-input tokens it trains on, and more training does not raise every capability: training on data unlike the language model's own can lower abilities the model already had~\citep{chen2024internvl25}.
Reports on recent vision-language models also find that the quality and balance of the data matter more than its scale~\citep{dai2024nvlm,chen2024internvl25,tong2024cambrian}, and in visual instruction tuning a well-chosen 15--20\% of the data nearly matches training on all of it~\citep{liu2024tive,wu2024icons}.
Finding the data that matters therefore pays off twice: it lowers the cost of this stage, and by reaching the same performance in fewer updates it limits the risk that prolonged training erodes abilities the model already had. However, finding that data is not easy at scale, and multimodal data is no exception. In visual training, existing selection methods often do no better than random selection~\citep{lee2024coincide,naharas2025xmas}, and the same holds for text data on pools of millions of samples~\citep{xia2024rethinking,ivison2025largescale}.

Influence-based selection offers a principled way to find that data, because it estimates how training on each sample would change the model's loss on target data. It ranks samples by how well their gradients align with a \emph{reference gradient}, the gradient of a loss on some high-quality target data, so a high score predicts that a step on the sample lowers that loss~\citep{pruthi2020tracin,xia2024less}. Training on a LESS-selected 5\% of instruction data often outperforms training on all of it~\citep{xia2024less}, and ICONS carries the approach to vision-language models, selecting 20\% of the LLaVA-665K visual instruction-tuning set~\citep{wu2024icons}. Both select data for instruction tuning, where every sample pairs a question with its answer, and both compute the reference on the target data's correct answers alone. However, midtraining data mixes captions, questions, documents and videos with audio, and its samples vary widely in format.
This paper therefore asks the following question.
\begin{center}
\itshape Can we use influence scores to select high-quality data
to \\ improve midtraining efficiency for multimodal understanding?
\end{center}

\begin{figure}[t]
\centering
\includegraphics[width=\linewidth]{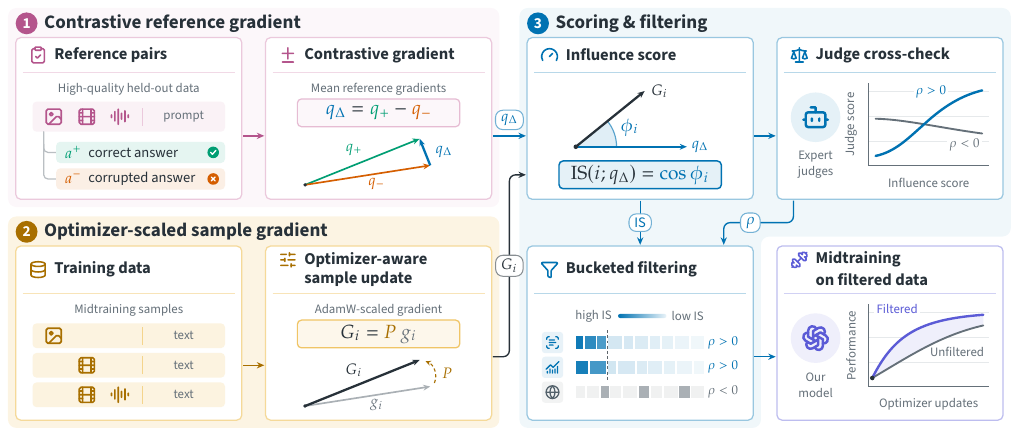}
\caption{System overview of contrastive influence scoring and bucketed filtering. (1) Correct and corrupted answers on the same media and prompt give the contrastive reference gradient $q_\Delta$. (2) Each training sample gives its AdamW-scaled gradient $G_i$. (3) Its influence score (IS) is the cosine similarity between $G_i$ and $q_\Delta$. A judge cross-check verifies that IS correlates positively with judged correctness ($\rho > 0$) in each task bucket. Inside each validated image bucket, we keep top-ranked whole samples up to a quarter of the bucket's model-input tokens, and every other part of the training mixture is subsampled at random to the same quarter. Midtraining on this filtered data (Filtered arm) improves image benchmarks faster than unfiltered training (Unfiltered arm; Figure~\ref{fig:teaser}a, \S\ref{sec:efficiency}).}\label{fig:pipeline}
\end{figure}

We give an affirmative answer to this question for image data, and Figure~\ref{fig:pipeline} outlines our full pipeline. We study the question on MM-35B-A3B, a mixture-of-experts (MoE) model that reads text, images, video and audio. It starts from Qwen3.5-35B-A3B-Base~\citep{qwen2026qwen35} and goes through our multimodal pretraining stage. On 20 image benchmarks, unfiltered midtraining needs about $1.7\times$ as many updates to reach the filtered run's mean score (Figure~\ref{fig:teaser}a, \S\ref{sec:efficiency}). We also ablate on MM-8B, a dense model built the same way from Qwen3-8B-Base~\citep{yang2025qwen3}, which gives supporting evidence. Reaching this result meant overcoming two challenges, and we address each with its own technique.

\begin{figure}[t]
\centering
\includegraphics[width=\linewidth]{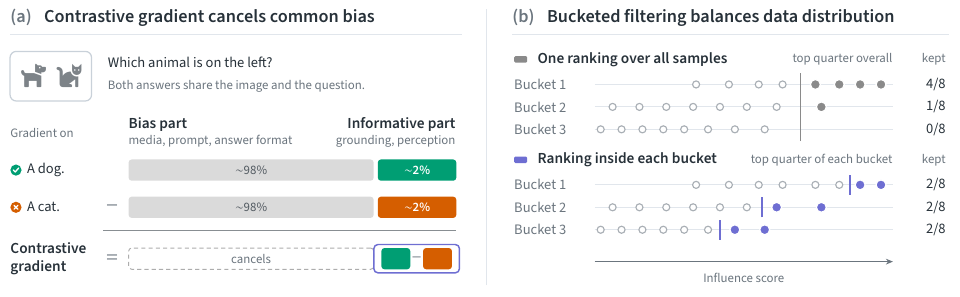}
\caption{The two challenges and the technique for each. (a) The gradient on an answer has a bias part shared by both answers ($\sim$98\% of the squared norm) and an informative part ($\sim$2\%). See Table~\ref{tab:norms}. Subtracting the corrupted-answer gradient from the correct-answer gradient cancels the bias part. (b) Influence scores sit at different levels across task buckets. One ranking over all samples keeps half of the high-scoring bucket while leaving low-scoring buckets far below a quarter. Ranking inside each bucket keeps a quarter of every bucket.}\label{fig:challenges}
\end{figure}

The first challenge is that side information in the reference gradient can bias the influence score. We build the reference gradient from high-quality held-out evaluation data. Its samples are of two types, question-answer (QA) pairs and captions, each with its image or video. We use QA samples as the example below. The cross-entropy loss is computed only on the \emph{trainable tokens}, which in a QA sample are the answer's tokens. Trainable tokens make up 10\% of input positions in the held-out evaluation data, and image and video tokens make up 86\% (\S\ref{sec:contrast}). We decompose the gradient on a QA sample into two parts (Figure~\ref{fig:challenges}a). The \emph{bias part} depends on side information that every answer to the question shares, such as the media, the prompt and the answer format. The \emph{informative part} changes with the answer and reflects the understanding we care about, such as correct grounding and visual perception. On our model, the bias part makes up most of the usual reference gradient, which uses the original evaluation samples alone (\S\ref{sec:contrast}). An influence score against that reference is therefore biased by side information unrelated to sample quality, such as an image's background or the question-answer format. In all six domains of our training data, these scores correlate negatively with the quality ratings that judge models give (Figure~\ref{fig:teaser}b). We remove the bias part with a \emph{contrastive} reference gradient. For each held-out evaluation sample, we construct a corrupted version with the same media and format, such as a corrupted answer to the same question in QA. Taking the original gradient minus the corrupted gradient cancels the shared bias part. Under this reference, the scores correlate positively with the judges' ratings in all six domains. We also show that the contrastive reference gradient is closely related to the gradient of Group Relative Policy Optimization (GRPO), a reinforcement learning method~\citep{shao2024deepseekmath}. Each training sample's \emph{influence score} is the cosine between its optimizer-scaled gradient and this reference.

The second challenge is severe heterogeneity across task categories. Influence scores sit at different levels across task categories, so one ranking over all samples orders them partly by category (Figure~\ref{fig:challenges}b). Figure~\ref{fig:shares} shows the effect on labelled image samples. Ranking all samples together therefore creates severe category imbalance and sharply changes the data composition, with low-scoring categories nearly vanishing from the filtered data. We handle this with \emph{bucketed filtering}, which treats each task category as a bucket. Each bucket holds samples from similar sources and tasks, making their influence scores more comparable.
The filter ranks samples by their influence score inside each bucket alone. It keeps the top-ranked whole samples up to the same share of each bucket's model-input tokens, so the filtered data keeps the buckets' proportions. Ranking inside buckets also agrees better with the judge labels than one ranking over all samples (\S\ref{sec:bucketing}). Following LESS, we compute these scores offline once from a fixed checkpoint. The resulting ranking stays stable across checkpoints (\S\ref{sec:checkpoint}), can be reused across runs, and can be audited against judge ratings before training starts.

We summarize the paper's contributions as follows.
\begin{itemize}
  \item \textbf{A contrastive reference gradient for influence scoring.} The standard reference gradient is the gradient of the loss on high-quality held-out evaluation data. We replace it with a contrastive reference gradient, computed as the difference between the gradients on each evaluation sample and a corrupted version with the same media and format. The difference cancels the bias part that both versions share, which removes about 98\% of the squared norm of the standard reference (\S\ref{sec:contrast}). Removing it raises the rank correlation between the influence score and judged correctness in all six domains of our training data, from between $-0.27$ and $-0.03$ to between $+0.06$ and $+0.24$ (Figure~\ref{fig:judges}). Samples with higher influence scores are then judged correct more often, so filtering by the score tends to keep higher-quality samples.
  \item \textbf{Bucketed filtering.} Bucketed filtering addresses the second challenge, the heterogeneity of influence scores across task categories. It treats each task category as a bucket and ranks samples by their influence score inside each bucket alone. It keeps the top-ranked whole samples up to the same share of each bucket's model-input tokens, so the filtered data keeps the buckets' proportions. Ranking inside buckets also agrees better with judged correctness. Over 1,581 labelled image samples, the rank correlation rises from $+0.07$ under one image-wide ranking to $+0.15$ under ranking inside buckets (\S\ref{sec:bucketing}). The filter therefore preserves the data composition across task categories and keeps higher-quality samples inside each bucket.
  \item \textbf{A more efficient midtraining run.} We run midtraining twice from the same starting checkpoint of our model, once on unfiltered data and once on filtered data. In the image data we rank whole samples inside each bucket by their influence score and keep the top-ranked ones up to a quarter of that bucket's model-input tokens. Every other part of the training mixture is subsampled at random to the same quarter. Filtering makes midtraining more efficient. On 20 image benchmarks, unfiltered training needs about 1.7 times as many updates to reach the score filtered training reaches at 60 updates (\S\ref{sec:efficiency}). An ablation on the dense model further shows that keeping the top half and top quarter lowers image benchmark perplexity by about 4\% and 9\%, respectively (\S\ref{sec:eightb}).
\end{itemize}

\section{Related Work}
Our work builds on gradient-based data selection and resolves two obstacles that arise in multimodal midtraining: side-information bias in direct reference gradients and score heterogeneity across task categories. Below we focus on the most closely related methods and how our approach differs from each; Appendix~\ref{app:related-work} reviews broader background on multimodal midtraining, curvature-based data attribution, and non-gradient data curation.

\para{Offline and online influence-based data selection.}
Our scoring formulation is closest to LESS~\citep{xia2024less}, which computes first-order, Adam-preconditioned cosine gradient similarity offline at a fixed checkpoint for text instruction tuning. In vision-language models, ICONS~\citep{wu2024icons} extends LESS to visual instruction tuning by voting over per-task validation gradients, and CHIPS~\citep{zhuang2026chips} applies curvature-aware influence to continual pretraining of CLIP encoders. Online methods instead rescore candidate batches dynamically at every training step—GREATS~\citep{wang2024greats} in raw gradient space and OPUS~\citep{wang2026opus} in the optimizer's update space via ghost gradient projections.
\emph{Key differences.} Unlike GREATS and OPUS, we adopt LESS's offline, single-pass paradigm: our content-group correctness correlations remain broadly similar across midtraining checkpoints (\S\ref{sec:checkpoint}), so scoring once avoids training-loop overhead, yields a reusable filtered pool, and enables pre-training judge audits to leave unsupported buckets unranked (\S\ref{sec:bucketing}). Unlike LESS, which requires a warmup stage to initialize Adam states across multiple checkpoints, our midtraining checkpoint already carries saved AdamW states (\S\ref{sec:checkpoint}). Unlike LESS, ICONS and CHIPS, we also target heterogeneous multimodal midtraining and replace the direct reference gradient with a contrastive one.

\para{Removing bias via contrastive and preference-aligned references.}
Several recent text-only methods address the failure of direct reference gradients by refining the target direction or gradient representation. \citet{he2024what} isolate harmful fine-tuning examples by contrasting gradients on harmful versus safe completions of the same prompt, and IF-GUIDE~\citep{coalson2025ifguide} uses differential token-level influence to suppress toxic training data without flagging benign surface patterns. CIGA~\citep{gu2026ciga} mitigates surface-form and formatting bias in gradient attribution by filtering sensitive layers and fusing semantic representations. In preference-aligned selection, ROSE~\citep{wu2025rose} builds its validation gradient from a pairwise preference loss over preferred and dispreferred responses, and PRISM~\citep{lin2026prism} weights target examples using model preferences; these constructions parallel DPO~\citep{rafailov2023dpo} and GRPO~\citep{shao2024deepseekmath,wu2025ittakestwo}.
\emph{Key differences.} Prior work operates on text-only safety or instruction tuning. Our multimodal samples contain 77--97\% image or video tokens; this input share does not measure the size of gradient bias. We pair each held-out benchmark sample with a corrupted negative sharing its media, prompt and output format. The construction covers five target types. The resulting reference retains 2.1\% of the direct reference's squared norm (\S\ref{sec:contrast}) and is proportional to the two-answer GRPO gradient under Lemma~\ref{lem:grpo}.

\para{Task balance and multimodal data selection.}
A central obstacle in applying scalar influence scores to multi-task pools is that baseline score levels shift across tasks, causing global ranking to distort data composition. In text instruction tuning, BIDS~\citep{dai2025bids} observes this exact task-bias failure in LESS and addresses it with instance-level normalization across per-task references and iterative selection favoring underrepresented tasks. In pretraining, Quad~\citep{zhang2025quad} pairs influence scores with cluster-level diversity, while DoReMi~\citep{xie2023doremi}, RegMix~\citep{liu2025regmix} and CLIMB~\citep{diao2025climb} optimize domain weights directly. For vision-language instruction tuning, TIVE~\citep{liu2024tive} combines instance influence with task difficulty, COINCIDE~\citep{lee2024coincide} transfers proxy concept-skill clusters, SSR~\citep{lyu2026ssr} performs submodular coverage over capability--style profiles at million scale, and XMAS~\citep{naharas2025xmas} clusters cross-modal alignment trajectories—noting that prior multimodal selectors often trail random selection.
\emph{Key differences.} Unlike BIDS, which normalizes across multiple per-task references via iterative selection, our bucketed filtering uses a single contrastive reference and ranks whole samples inside each task-category bucket up to a fixed token share. This directly preserves the midtraining mixture's category proportions while raising agreement with judged correctness from $\rho = +0.07$ to $+0.15$ (\S\ref{sec:bucketing}).

\section{Method}
Our method turns held-out evaluation data into a filter for the image data, and Figure~\ref{fig:pipeline} traces it from the reference pairs through the judge check and bucketed filtering to midtraining on the filtered data. \S\ref{sec:is} defines the influence score, and \S\ref{sec:contrast} the contrastive reference gradient it is computed against. \S\ref{sec:bucketing} describes the bucketed filter and checks its ranking against judge labels.

\subsection{Influence score}\label{sec:is}
\begin{wrapfigure}{r}{0.37\textwidth}
\vspace{-12pt}
\centering
\includegraphics[width=\linewidth]{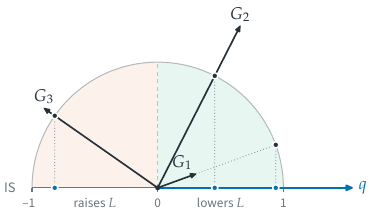}
\caption{IS depends only on the direction of each sample gradient $G_i$. Scaling each $G_i$ to unit length (dots) and projecting onto the $q$ axis gives $\mathrm{IS}(i; q)$. Although $G_2$ has a larger inner product with $q$, $G_1$ aligns more closely with $q$ and receives a higher IS.}\label{fig:cosine-is}
\end{wrapfigure}
The influence score (IS) of a training sample $i$ predicts whether one optimizer step on $i$ would lower a loss on held-out evaluation data, so its first ingredient is that step. Fix a checkpoint with parameters $\theta$, and let $g_i = \nabla_\theta \ell_i(\theta)$ be the gradient of the training loss $\ell_i$ on sample $i$. In our runs $\ell_i$ is the mean cross-entropy over sample $i$'s trainable tokens, although the construction applies to any differentiable loss. An adaptive optimizer rescales each gradient through a \emph{preconditioner} $P$, a matrix built from the optimizer's saved state and therefore identical for every sample at a fixed checkpoint.
We denote the \emph{optimizer-scaled gradient} by
\begin{equation}
  G_i = P\, g_i.
\end{equation}
Here we drop momentum and weight decay to isolate the effect of sample $i$'s own gradient. Plain gradient descent is the case $P = I$. AdamW~\citep{loshchilov2019adamw}, the optimizer in our training runs, uses the diagonal preconditioner
\begin{equation}
  P = \mathrm{diag}\!\left(\frac{1}{\sqrt{v} + \epsilon}\right), \qquad
  v = \frac{s^{(t)}}{1 - \beta_2^{\,t}},
\end{equation}
where squares, square roots and division act on each coordinate. Here $t$ is the checkpoint's training step, $s^{(t)}$ is AdamW's \emph{second-moment estimate}, the exponential moving average of squared training-batch gradients up to step $t$ with decay rate $\beta_2$, and $v$ is its bias-corrected value. The constant $\epsilon$ is a small stabilizer. We read $s^{(t)}$, $t$, $\beta_2$ and $\epsilon$ from the same checkpoint as $\theta$ and take no optimizer step, so $P$ stays fixed during scoring.

IS is the cosine between this scaled gradient and a \emph{reference gradient} $q$, the unscaled gradient at $\theta$ of a loss $L$ on held-out evaluation data:
\begin{equation}\label{eq:is}
  \mathrm{IS}(i; q) = \frac{\langle G_i, q\rangle}{\lVert G_i\rVert_2 \,\lVert q\rVert_2} \in [-1, 1].
\end{equation}
IS, multiplied by the two gradient norms, is the rate at which an infinitesimal step on sample $i$ lowers $L$.

\begin{lemma}\label{lem:is-rate}
Let $L$ be differentiable at $\theta$ with gradient $q = \nabla_\theta L(\theta)$, and let $G_i \neq 0$ and $q \neq 0$. For a step from $\theta$ to $\theta - \eta\, G_i$ with learning rate $\eta > 0$,
\begin{equation}
  \lim_{\eta \to 0^+} \frac{L(\theta) - L(\theta - \eta\, G_i)}{\eta}
  = \langle G_i, q\rangle
  = \mathrm{IS}(i; q)\, \lVert G_i\rVert_2 \, \lVert q\rVert_2 .
\end{equation}
\end{lemma}
See \S\ref{app:proof-is} for the proof.

Lemma~\ref{lem:is-rate} turns the sign and the ranking of IS into statements about $L$. For a small enough learning rate, a step on sample $i$ lowers $L$ when $\mathrm{IS}(i; q) > 0$ and raises it when $\mathrm{IS}(i; q) < 0$. The factor $\lVert q\rVert_2$ is the same for every sample. The factor $\lVert G_i\rVert_2$ varies between samples, and IS divides it out, so IS ranks samples by the direction of $G_i$ alone (Figure~\ref{fig:cosine-is}). The normalization with respect to  $\|G_i\|_2$ matters because gradient magnitude depends on sample length. In LESS, token-averaged losses produce smaller gradient norms for longer targets, so raw inner products favour short samples~\citep{xia2024less}. Cosine normalization removes this dependence on gradient magnitude. Gradient direction may still depend on sample length.

\subsection{Contrastive reference gradient}\label{sec:contrast}
This subsection defines the reference gradient $q_\Delta$ used in Equation~\eqref{eq:is} and explains why it outperforms a direct reference gradient. We first diagnose side-information bias in direct references (\S\ref{sec:contrast-bias}) and construct the contrastive reference from corrupted answer pairs (\S\ref{sec:contrast-def}). We then explain the bias cancellation with a decomposition model (\S\ref{sec:contrast-model}) and establish an exact equivalence to GRPO (\S\ref{sec:contrast-grpo}).

\subsubsection{Side-information bias in direct reference gradients}\label{sec:contrast-bias}
\begin{table}[t]
\centering\small
\caption{Share of model-input tokens that are image or video tokens, in our model's midtraining samples and in the held-out evaluation data. Training shares are estimates reconstructed from the record of the filtered data, pooled over filtered and unfiltered samples. The held-out evaluation row counts the exact tokens our model's processor produces for the 5,706 reference pairs.}\label{tab:tokens}
\begin{tabular}{@{}llll@{}}
\toprule
Source & Subset & Media counted & Share of input tokens \\
\midrule
Training samples & Image & image & 77--92\% \\
 & Video without audio & video & 97\% \\
 & Video with audio & video & 95--96\% \\
\midrule
Held-out evaluation data & All (trainable tokens: 10\%) & image and video & 86\% \\
\bottomrule
\end{tabular}
\end{table}

\begin{figure}[t]
\centering
\includegraphics[width=\linewidth]{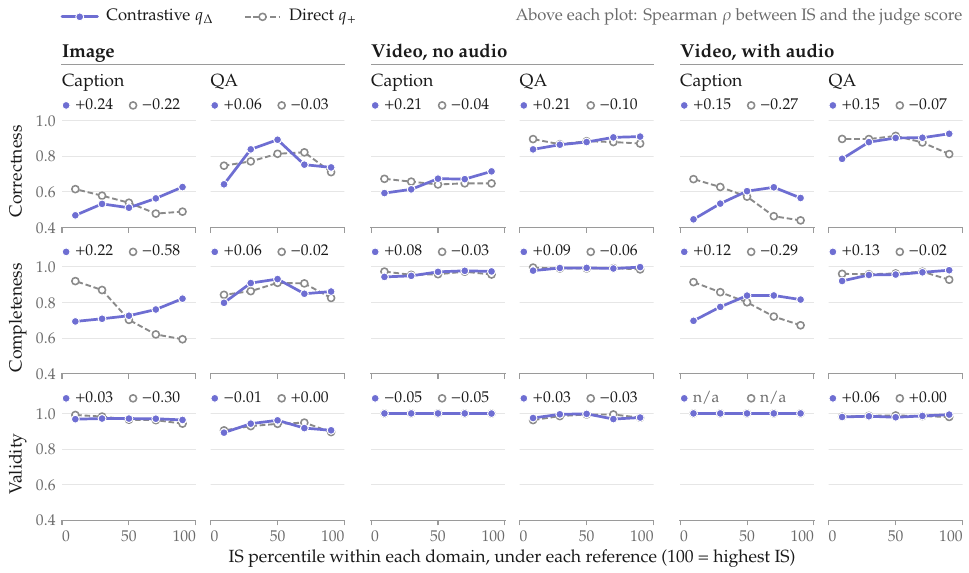}
\caption{Correctness and completeness correlate positively with IS under the contrastive reference $q_\Delta$ and negatively under the direct reference $q_+$ across all six domains, while validity stays near its ceiling. The labelled pool contains 5,666 midtraining samples. Domain plots omit 74 empty-prompt web-text samples and use valid judge means for each metric, with metrics in rows and domains in columns. Each point shows the mean judge score in one of five equal-count IS bins, with Spearman $\rho$ listed above each panel (n/a marks scores that equal 1 for every sample).}\label{fig:judges}
\end{figure}

We construct the held-out evaluation data from 5,706 high-quality question-answer and caption samples: 4,324 on images, 723 on videos without audio and 659 on videos with audio. Their targets include multiple-choice options, short open answers, coordinates or boxes, recognized text and captions. Computing a reference gradient directly on these samples introduces severe bias, which shows in two symptoms:
\begin{itemize}
  \item \textbf{Media dominate the input.} Image and video tokens fill an estimated 77--97\% of model-input positions in the training samples and 86\% in the held-out evaluation data (Table~\ref{tab:tokens}). Although media positions carry no loss, every trainable token attends to the media before it, so the loss gradient reaches the media positions through attention. Media properties can therefore affect the reference gradient, although token counts alone do not measure their contribution.
  \item \textbf{The direct score misranks samples.} In most domains of Figure~\ref{fig:judges}, a higher influence score under the direct reference does not indicate better data quality. Judged correctness is nearly uncorrelated with the score or even falls as the score rises. Across all six domains, the rank correlations lie between $-0.03$ and $-0.27$ (Figure~\ref{fig:teaser}b).
\end{itemize}

\subsubsection{Constructing the contrastive reference gradient}\label{sec:contrast-def}
\begin{figure}[t]
\centering
\includegraphics[width=\linewidth]{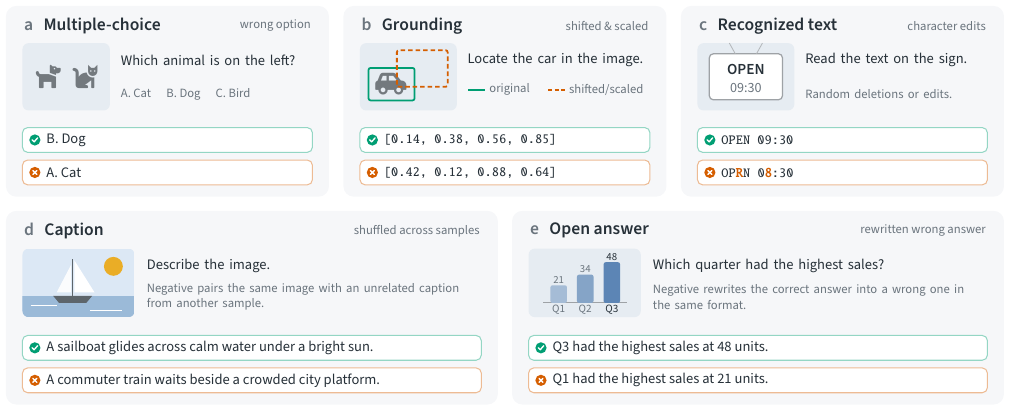}
\caption{Schematic examples of constructing corrupted negatives across five target types. Each negative preserves the media, prompt and output format while corrupting the target content, so the shared side information cancels in $q_\Delta = q_+ - q_-$. Green checkmarks mark original targets and orange crosses mark corrupted negatives. Appendix~\ref{app:negatives} lists the full rules.}\label{fig:negatives}
\end{figure}

\para{Reference pairs and corrupted negatives.} We remove this bias with a contrast motivated by Direct Preference Optimization (DPO)~\citep{rafailov2023dpo}, which trains on pairs of a preferred and a dispreferred answer to the same prompt and raises the likelihood of the first relative to the second. For each sample in the held-out evaluation data, we keep the benchmark's correct target as the positive and construct a corrupted target as the negative. The two targets share the sample's media and prompt and form a \emph{reference pair}. Each negative corrupts the target content while keeping the media, prompt and output format unchanged, so shared side information cancels in the gradient difference. The corruption rule matches the target type (Figure~\ref{fig:negatives}). For multiple-choice questions we substitute a wrong option, and for captions we pair the image or video with a caption from another sample. For grounding coordinates, boxes and trajectories we apply random spatial perturbations, while recognized text receives random character edits and open answers are rewritten into wrong alternatives. Appendix~\ref{app:negatives} details each corruption rule.

\para{Formal definition.} We use \emph{answer} for any target sequence, including captions. Write reference pair $m$, for $m = 1, \dots, M$, as an input $x_m$, its media and prompt, with the correct answer $a_m^+$ and the corrupted answer $a_m^-$. For an answer $a$ with $|a|$ tokens, let $\pi_\theta(a_t \mid x_m, a_{<t})$ be the model's probability of its $t$-th token given the input and the earlier tokens. Its mean cross-entropy over trainable tokens, which are the answer's tokens in a reference pair, is
\begin{equation}\label{eq:ell-m}
  \ell_m(a) = -\frac{1}{|a|}\sum_{t=1}^{|a|} \log \pi_\theta(a_t \mid x_m, a_{<t}).
\end{equation}
Weighting each pair by $1/M$, we define the unscaled gradients at $\theta$ for correct and corrupted answers, $q_+$ and $q_-$, and the \emph{contrastive reference gradient} $q_\Delta$ as their difference:
\begin{equation}
  q_+ = \frac{1}{M}\sum_{m=1}^{M} \nabla_\theta\, \ell_m(a_m^+), \qquad
  q_- = \frac{1}{M}\sum_{m=1}^{M} \nabla_\theta\, \ell_m(a_m^-), \qquad
  q_\Delta = q_+ - q_-.
\end{equation}
Since $q_\Delta$ is the gradient of the mean loss on correct answers minus the mean loss on corrupted answers, Lemma~\ref{lem:is-rate} gives a direct interpretation. A step on a sample with positive $\mathrm{IS}(i; q_\Delta)$ lowers, to first order, the loss on correct answers relative to corrupted ones, moving the model from corrupted answers toward correct ones.

\para{Validation with judge labels.} To test whether the contrast fixes the misranking under $q_+$, independent judges graded target correctness, completeness and validity on 5,666 midtraining samples (Figures~\ref{fig:judges} and~\ref{fig:teaser}b). Replacing $q_+$ with $q_\Delta$ flips the rank correlation with judged correctness from negative to positive in all six domains, reaching $\rho = +0.06$ to $+0.24$. These correlations are modest, and high-scoring samples can still contain incorrect answers or invented details. In the video domains, 1,882 scores were retained from earlier scoring attempts whose sample identities were verified but whose numerical agreement with the final scoring implementation was not established. Appendix~\ref{app:labels} gives the full per-domain and task-category analysis.

\subsubsection{Bias-cancellation model}\label{sec:contrast-model}

\begin{figure}[t]
\centering
\includegraphics[width=\linewidth]{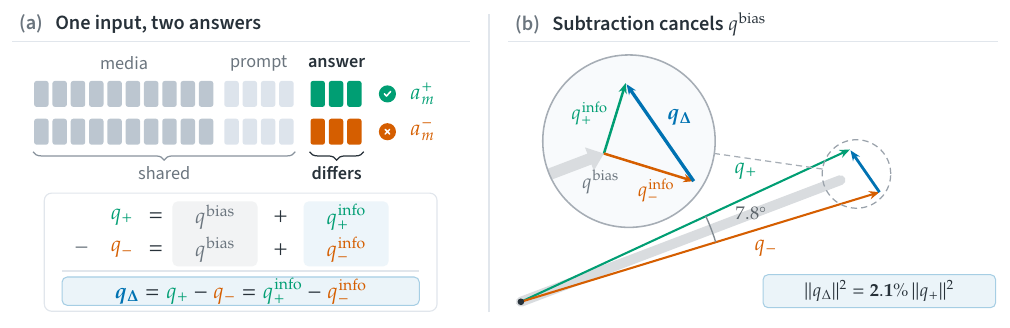}
\caption{Subtracting $q_-$ from $q_+$ removes the part of the gradient that both answers share. (a) The two answers of a reference pair share the media and prompt, so $q_+$ and $q_-$ share the bias part $q^{\mathrm{bias}}$. (b) Because $q^{\mathrm{bias}}$ dominates, $q_+$ and $q_-$ nearly coincide. Zooming in on their tips (circle) shows their difference $q_\Delta$, which retains only the informative parts. Lengths and angle of $q_+$ and $q_-$ are drawn to scale from Table~\ref{tab:norms}, while the split into $q^{\mathrm{bias}}$ and $q^{\mathrm{info}}$ is illustrative.}\label{fig:contrast}
\end{figure}

\para{Reference decomposition and norm evidence.} To make the intuition behind the contrast rigorous, we present a hypothetical model (Figure~\ref{fig:contrast}a--b) in which subtracting the two answers of each pair cancels the part of the gradient that does not depend on the answer. The model splits $q_+$ and $q_-$ into two parts,
\begin{equation}
  q_+ = q^{\mathrm{bias}} + q^{\mathrm{info}}_+, \qquad
  q_- = q^{\mathrm{bias}} + q^{\mathrm{info}}_-.
\end{equation}
The \emph{bias part} $q^{\mathrm{bias}}$ stays the same when the answer changes; it can come from the media, the prompt or the answer format, which the two answers of a pair share. The \emph{informative parts} $q^{\mathrm{info}}_+$ and $q^{\mathrm{info}}_-$ change with the answer and reflect what makes it correct or wrong. Under this model, the bias part cancels in the contrastive reference gradient and only the informative parts remain:
\begin{equation}
  q_\Delta = q^{\mathrm{info}}_+ - q^{\mathrm{info}}_-.
\end{equation}
Table~\ref{tab:norms} suggests that the bias part dominates. In our experiment, we find that $q_+$ and $q_-$ are nearly parallel with $\cos(q_+, q_-) = 0.991$, and $q_\Delta$ keeps only 2.1\% of the squared norm of $q_+$. An earlier dense model, with 760 question-answering pairs, shows the same pattern: a cosine of $0.983$, with 3\% of the squared norm left in $q_\Delta$. These measurements are consistent with a large shared component, but do not identify the bias and informative components separately. We also assume that correct answers are relatively unique while errors are diverse, so the gradients of different errors partly cancel. This assumption has not been tested directly.

\para{Leaving training-sample gradients uncontrasted.} The contrast removes the bias part from the reference gradient and leaves the training sample's gradient unchanged. Under the same model, $G_i = G^{\mathrm{bias}}_i + G^{\mathrm{info}}_i$, where $G^{\mathrm{bias}}_i$ comes from the sample's media, prompt and format. We build no contrast for $G_i$, for three reasons. First, some training samples, such as interleaved web pages and empty-prompt text, have no clearly delimited answer. Defining a comparable corrupted target for them requires additional rules. Second, high-quality negatives for the training data would be expensive. The reference needs one corrupted answer for each of its 4,324 image pairs. The scored data hold 1,775,738 image and video samples (Table~\ref{tab:counts}), and each would need its own negative and a second backward pass. Third, the contrast already removes the largest bias term. Up to the norms in Equation~\eqref{eq:is}, the influence score is the inner product $\langle G_i, q\rangle$, and the two references split it into these terms.
\begin{align}
  \langle G_i, q_+\rangle &= \langle G^{\mathrm{bias}}_i, q^{\mathrm{bias}}\rangle + \langle G^{\mathrm{bias}}_i, q^{\mathrm{info}}_+\rangle + \langle G^{\mathrm{info}}_i, q^{\mathrm{bias}}\rangle + \langle G^{\mathrm{info}}_i, q^{\mathrm{info}}_+\rangle, \\
  \langle G_i, q_\Delta\rangle &= \langle G^{\mathrm{bias}}_i, q_\Delta\rangle + \langle G^{\mathrm{info}}_i, q_\Delta\rangle.
\end{align}
In the direct score, the product of the two bias parts $\langle G^{\mathrm{bias}}_i, q^{\mathrm{bias}}\rangle$ can dominate, since $q^{\mathrm{bias}}$ makes up most of $q_+$. The contrastive reference removes every term that contains $q^{\mathrm{bias}}$. The bias of the training sample then enters only through $\langle G^{\mathrm{bias}}_i, q_\Delta\rangle$. By the Cauchy--Schwarz inequality, its absolute value is at most $\lVert G^{\mathrm{bias}}_i\rVert_2 \lVert q_\Delta\rVert_2$. Approximating $\lVert q^{\mathrm{bias}}\rVert_2$ by $\lVert q_+\rVert_2$ makes this unnormalized bound about a seventh of the corresponding bound on the removed term (Table~\ref{tab:norms}). This comparison does not bound the residual bias in IS, which also divides by the reference norm. The remaining term has not been measured, and removing it is left for future work.

\begin{table}[t]
\centering\small
\caption{Squared norms of our model's reference gradients at the starting checkpoint, by parameter group. The gradients are taken over 5,706 reference pairs and cover 36,320,263,552 parameters. Per-modality norms have not been measured.}\label{tab:norms}
\begin{tabular}{@{}lrrrr@{}}
\toprule
Parameter group & $\lVert q_+\rVert^2$ & $\lVert q_-\rVert^2$ & $\lVert q_\Delta\rVert^2$ & $\lVert q_\Delta\rVert^2 / \lVert q_+\rVert^2$ \\
\midrule
Language model & 92.2470 & 98.6922 & 1.8839 & 2.0\% \\
Visual adaptor (trainable part) & 0.1626 & 0.1503 & 0.0087 & 5.3\% \\
Audio tower & 0.0346 & 0.0362 & 0.0028 & 8.0\% \\
\midrule
Total & 92.4442 & 98.8787 & 1.8954 & 2.1\% \\
\bottomrule
\end{tabular}
\end{table}

\subsubsection{Connection to GRPO}\label{sec:contrast-grpo}
The contrast has an exact counterpart in Group Relative Policy Optimization (GRPO)~\citep{shao2024deepseekmath}. Treat each reference pair as a GRPO group of two answers, with reward 1 for the correct answer and 0 for the corrupted one. GRPO's advantage subtracts the group's mean reward and divides by its standard deviation, so the two answers receive opposite advantages, $\hat A(a_m^+) = c$ and $\hat A(a_m^-) = -c$ for a constant $c > 0$. We omit the KL penalty. Clipping is inactive at $\theta = \theta_{\mathrm{old}}$ (Appendix~\ref{app:proof-grpo}), so the GRPO objective on the $M$ pairs is
\begin{equation}
  J(\theta) = \frac{1}{M}\sum_{m=1}^{M} \frac{1}{2}\sum_{a \in \{a_m^+,\, a_m^-\}} \frac{\hat A(a)}{|a|}\sum_{t=1}^{|a|} \frac{\pi_\theta(a_t \mid x_m, a_{<t})}{\pi_{\theta_{\mathrm{old}}}(a_t \mid x_m, a_{<t})},
\end{equation}
where $\theta_{\mathrm{old}}$ is the policy that GRPO samples from. The following lemma connects the gradient of $J$ to the contrastive reference gradient.

\begin{lemma}\label{lem:grpo}
At $\theta = \theta_{\mathrm{old}}$, the gradient of the GRPO objective on the reference pairs is
\begin{equation}
  \nabla_\theta J(\theta) = -\frac{c}{2}\, q_\Delta .
\end{equation}
\end{lemma}
Appendix~\ref{app:proof-grpo} gives the proof. The identity holds for answers of any length, because $J$, like $\ell_m$, divides the token sum of each answer by that answer's own length.

Lemma~\ref{lem:grpo} shows that, for a group of two answers, GRPO's group contrast reduces to the subtraction in $q_\Delta$. It also gives the influence score an intuitive meaning. An unpreconditioned GRPO step on the reference pairs ascends $J$, so by Lemma~\ref{lem:grpo} it moves the model along $-q_\Delta$, and our approximation to a training step on sample $i$ moves it along $-G_i$. The influence score $\mathrm{IS}(i; q_\Delta)$ is the cosine between these two step directions, so a sample with a high score pushes the model the same way GRPO would: toward correct answers and away from corrupted ones. Ranking by $\mathrm{IS}(i; q_\Delta)$ thus looks for training samples that imitate a GRPO update. Two answers per question are enough for this, since \citet{wu2025ittakestwo} find that GRPO with two answers per question performs nearly as well as with sixteen. The analogy has one limit: GRPO samples its answers from the current model, while our answers are fixed in advance.

\begin{takeaway}
\textbf{Finding 1 (Contrastive reference removes side-information bias).}
Scores against direct reference gradients ($q_+$) correlate negatively with judged correctness across all six domains. The shared-bias model offers one explanation. Subtracting a corrupted-answer gradient ($q_\Delta = q_+ - q_-$) removes about 98\% of the squared norm, flips the correlation positive in every domain, and makes $-q_\Delta$ proportional to the two-answer GRPO ascent direction under Lemma~\ref{lem:grpo}.
\end{takeaway}

\subsection{Bucketed filtering}\label{sec:bucketing}
\begin{figure}[t]
\centering
\begin{minipage}[c]{0.562\linewidth}
\includegraphics[width=\linewidth]{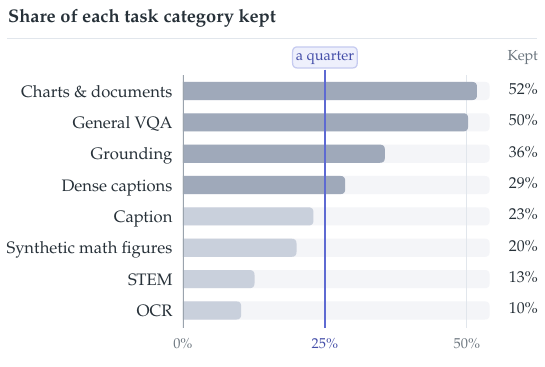}
\end{minipage}\hfill
\begin{minipage}[c]{0.41\linewidth}
\caption{Influence scores sit at different levels across image tasks. We rank all 1,581 labelled image samples from our model together and plot the share of each displayed category in the top 25\%. OCR combines text transcription and rendered problem text; STEM combines diagram descriptions and knowledge QA. Merged shares are weighted by sample count. Charts \& documents (52\%) and General VQA (50\%) sit above 25\%, while OCR (10\%) and STEM (13\%) fall below. The vertical line marks the uniform 25\% target.}\label{fig:shares}
\end{minipage}
\end{figure}

\para{Task imbalance from one ranking over all samples.} We now use the influence score $\mathrm{IS}(i; q_\Delta)$ of \S\ref{sec:is} and~\S\ref{sec:contrast} to filter the training data. The filter keeps the highest-scoring samples, and it has to do so without changing which kinds of task the model trains on. One ranking over all samples together changes exactly that, because influence scores sit at different levels in different kinds of task. Figure~\ref{fig:shares} measures the gap on the labelled image samples. One ranking keeps about half of the chart and document samples and General VQA samples, while OCR and STEM stay far below a quarter. A sample can then rank high because its whole kind of task scores high, and a kind of task that scores low can nearly vanish from the filtered data. This motivates bucketing: we group the samples by the kind of task they pose and rank inside each group.

\begin{figure}[t]
\centering
\includegraphics[width=\linewidth]{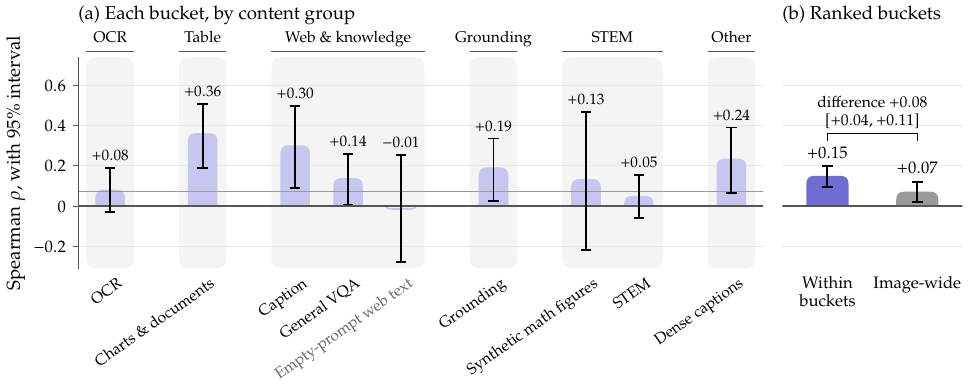}
\caption{Ranking inside buckets agrees with judged correctness better than a single image-wide ranking. (a) Spearman correlation between IS and judged correctness inside each bucket, grouped by content type (Table~\ref{tab:categories}). The grey line marks the image-wide correlation from (b). The empty-prompt web-text bucket has a negative point estimate, so the filter leaves it unranked. (b) Overall correlation across the 1,581 labelled samples in the eight ranked buckets, comparing the pooled correlation of within-bucket percentile ranks of both IS and correctness against their image-wide Spearman correlation. Error bars and brackets show 95\% bootstrap intervals.}\label{fig:buckets}
\end{figure}

\para{Ranking inside buckets.} The filter therefore works bucket by bucket. A \emph{bucket} is a group of training samples that pose the same kind of task, and we form the buckets by rules on the source dataset and the prompt. Scoring gives every sample one influence score, computed at a fixed \emph{scoring checkpoint} with its associated optimizer states (Appendix~\ref{app:setup}). Ranking is internal to a bucket: a sample's score places it among the samples of its own bucket alone. Inside each bucket we then keep the top-ranked whole samples up to a share $\alpha$ of that bucket's model-input tokens. In this paper the buckets are the task categories named in Figure~\ref{fig:buckets} and listed in Table~\ref{tab:categories}. The filter acts on the image data, with $\alpha$ set to a quarter. Each ranked bucket keeps the prefix nearest its token quota; unranked buckets and the rest of the mixture are subsampled at random to the same quarter. The filtered data preserves bucket proportions up to whole-sample rounding.

\para{Agreement with the judge labels.} Because all influence scores are computed offline before training begins, we can interpret and audit the signal directly against external judge labels. Figure~\ref{fig:buckets} shows that bucketing makes the influence score agree better with the judge labels. Across the 1,581 labelled samples in eight ranked buckets, the correlation with mean judged correctness rises from $\rho = +0.07$ image-wide to $+0.15$ within buckets. The latter first converts both IS and correctness to percentile ranks within each bucket, then computes their pooled Spearman correlation. The paired gain is $+0.08$, with a 95\% bootstrap interval of $[+0.04, +0.11]$ (Figure~\ref{fig:buckets}b). Seven of the eight ranked buckets exceed the image-wide correlation; STEM remains below it (Figure~\ref{fig:buckets}a). The intervals for OCR, STEM and synthetic math figures include zero, so positive point estimates alone provide limited evidence within those categories. Empty-prompt web text has a negative correlation. The judge cross-check of Figure~\ref{fig:pipeline} therefore leaves that bucket unranked, and the filter subsamples it at random to the same proportion for training.

\begin{takeaway}
\textbf{Finding 2 (Bucketed filtering preserves task balance and improves quality ranking).}
Global ranking across heterogeneous image tasks distorts the data mixture because influence scores sit at different levels across categories. Ranking inside each task bucket preserves category proportions and substantially strengthens agreement with judged correctness.
\end{takeaway}

\section{Experiments}
\subsection{Setup}\label{sec:setup}
Our model is MM-35B-A3B, an MoE language model that reads text, images, video and audio. It is Qwen3.5-35B-A3B-Base~\citep{qwen2026qwen35} after our multimodal pretraining stage, and the \emph{starting checkpoint} is the one that ends that stage. To further improve its visual understanding, we continue from that starting checkpoint with a short midtraining stage on high-quality multimodal data that mixes images and video with text and audio. In this study we restrict the filter to the image data: inside each ranked bucket of \S\ref{sec:bucketing} we rank whole samples by their influence score and keep the top-ranked ones up to a quarter of that bucket's model-input tokens, and every other part of the training mixture is subsampled at random to the same quarter. Applying the filter to other modalities, such as video and audio, is left for future work. The scores are computed using the starting checkpoint against the contrastive reference gradient $q_\Delta$ of \S\ref{sec:contrast}, and Table~\ref{tab:arms} gives an overview of the token counts.

\para{Filtered against unfiltered training.} In this experiment we systematically investigate the effect of the influence-score filter on the model's visual understanding.
We run midtraining twice from the same starting checkpoint, once on filtered and once on unfiltered data, and compare the two runs on image benchmarks.
The two runs share everything except their data (Appendix~\ref{app:setup}). The Unfiltered arm draws from a pool of 18.24 billion model-input tokens and has a configured horizon of 240 updates. The Filtered arm draws from the filtered quarter, 4.56 billion tokens, and ends at 60 updates. These token counts describe the available data pools. The reported checkpoints may consume only part of each pool. Table~\ref{tab:control} and Figure~\ref{fig:teaser}a compare the two arms.

\begin{table}[t]
\centering\small
\caption{The Filtered arm trains on a quarter of our model's midtraining pool, and 8\% of its tokens are filtered by influence score. Inside each ranked image bucket we keep the top-ranked whole samples up to a quarter of the bucket's model-input tokens, and every other part of the training mixture is subsampled at random to the same quarter. Pool and kept give the sizes of the data pools available to the Unfiltered and Filtered arms, respectively. Appendix~\ref{app:setup} and Table~\ref{tab:counts} break down the part subsampled at random.}\label{tab:arms}
\begin{tabular}{@{}lrrr@{}}
\toprule
How the quarter was chosen & Pool & Kept & Share of kept \\
\midrule
Filtered by influence score & 1.44B & 0.36B & 8\% \\
Subsampled at random & 16.80B & 4.20B & 92\% \\
\midrule
Total & 18.24B & 4.56B & 100\% \\
\bottomrule
\end{tabular}
\end{table}

\para{Evaluations.} The filtered-versus-unfiltered score comparison uses one set of 20 image benchmarks, each scored at five shots and listed in Table~\ref{tab:control}.
We split the benchmarks into eight categories, and we report the mean of each category's benchmarks and the mean of those eight means.

Our judge-label analyses use correctness as the common quality metric for clarity and simplicity. Figure~\ref{fig:judges} supports this choice: completeness generally follows the same trend as correctness, while validity scores lie close to their ceiling and provide little discrimination between samples.

\subsection{Filtered against unfiltered training}\label{sec:efficiency}
\para{Filtered training reaches higher scores at matched updates.}
At matched update counts, the Filtered arm's mean of eight category means exceeds the Unfiltered arm's by $+1.24$ points at 40 updates and $+0.80$ at 60 (Table~\ref{tab:control}). In Figure~\ref{fig:teaser}a, the Filtered arm's mean of eight category means reaches 60.42 at 60 updates. Using the Unfiltered arm's checkpoints at 40 and 60 updates together with checkpoints at 100 and 300 updates from the standard continuation, a fitted power law reaches the same level at about 103 updates (Appendix~\ref{app:training}). The fitted unfiltered curve therefore needs about 1.7 times as many updates to reach that level. This ratio excludes offline scoring cost and does not measure end-to-end wall-clock speedup. The only categories that favour the Unfiltered arm at both update counts are visual math and knowledge grounded in images.

The label analysis suggests why visual math and knowledge grounded in images do not gain. STEM and synthetic math figures have weak correlations between influence score and judged correctness, at $+0.050$ and $+0.135$, respectively (Figure~\ref{fig:buckets}a). Both bootstrap intervals include zero (Table~\ref{tab:categories}), so the evidence for quality ranking within these buckets is limited. The lack of gain in those two benchmark categories (Table~\ref{tab:control}) is consistent with this weaker signal.

\begin{table}[t]
\centering\small\setlength{\tabcolsep}{3.8pt}\settowidth{\scorew}{\textbf{00.00}}
\caption{Our model's scores on the 20 image benchmarks at the starting checkpoint (Start) and after 40 and 60 midtraining updates of the Unfiltered and Filtered arms. Every benchmark is scored with five in-context examples. Shaded rows report category means; the final row averages the eight category means with equal weight. Bold indicates the higher score between arms at each update count. Bars show Filtered minus Unfiltered at 40 and at 60 updates on a shared logarithmic scale, with length proportional to $\log_{10}(1+|\Delta|)$; blue denotes gains and grey denotes losses.}\label{tab:control}
\begin{tabular}{lrrrrrll}
\toprule
 & & \multicolumn{2}{c}{40 updates} & \multicolumn{2}{c}{60 updates} & \multicolumn{2}{c}{$\Delta$ vs. Unfiltered} \\
\cmidrule(lr){3-4}\cmidrule(lr){5-6}\cmidrule(lr){7-8}
Capability category and benchmark & \textcolor{refcol}{Start} & Unfiltered & Filtered & Unfiltered & Filtered & \multicolumn{1}{c}{40} & \multicolumn{1}{c}{60} \\
\midrule
\catrow{Fine-grained perception and visual search}{70.63}{71.82}{71.94}{71.39}{72.35}{+0.12}{+0.96}
\benchrow{MMVP}{64.00}{66.67}{67.33}{66.67}{68.67}{+0.66}{+2.00}
\benchrow{BLINK}{67.30}{67.65}{67.86}{68.44}{67.75}{+0.21}{-0.69}
\lastbenchrow{V$^{*}$}{80.60}{81.15}{80.63}{79.06}{80.63}{-0.52}{+1.57}
\midrule
\catrow{General visual understanding}{79.77}{78.25}{79.21}{77.89}{78.56}{+0.95}{+0.68}
\benchrow{MMBench\_EN}{86.20}{84.44}{85.84}{83.90}{85.29}{+1.40}{+1.39}
\benchrow{MMStar}{66.80}{64.87}{65.87}{64.47}{64.80}{+1.00}{+0.33}
\lastbenchrow{MMBench\_CN}{86.30}{85.45}{85.91}{85.29}{85.60}{+0.46}{+0.31}
\midrule
\catrow{Spatial and compositional reasoning}{50.28}{46.43}{49.05}{48.41}{49.84}{+2.63}{+1.43}
\benchrow{ReMI (Instruct\_CoT)}{71.20}{59.73}{69.50}{66.35}{70.46}{+9.77}{+4.11}
\benchrow{ZEROBench}{0.00}{0.00}{1.00}{1.00}{3.00}{+1.00}{+2.00}
\benchrow{OmniSpatial}{51.50}{50.16}{51.08}{50.88}{51.14}{+0.92}{+0.26}
\lastbenchrow{RealWorldQA}{78.40}{75.82}{74.64}{75.42}{74.77}{-1.18}{-0.65}
\midrule
\catrow{Visual math and diagram reasoning}{59.88}{60.05}{59.43}{59.87}{59.56}{-0.62}{-0.30}
\benchrow{MathVision}{32.47}{32.47}{31.87}{32.17}{32.04}{-0.60}{-0.13}
\lastbenchrow{AI2D}{87.30}{87.63}{86.98}{87.56}{87.08}{-0.65}{-0.48}
\midrule
\catrow{Knowledge grounded in images}{48.65}{51.36}{50.88}{50.67}{50.05}{-0.48}{-0.62}
\benchrow{SimpleVQA}{34.00}{37.38}{37.19}{37.23}{37.43}{-0.19}{+0.20}
\lastbenchrow{MMMU}{63.30}{65.33}{64.56}{64.11}{62.67}{-0.77}{-1.44}
\midrule
\catrow{OCR and text understanding}{63.50}{64.72}{64.85}{64.59}{65.42}{+0.13}{+0.82}
\benchrow{OCRBench}{81.00}{81.30}{81.80}{81.70}{81.60}{+0.50}{-0.10}
\lastbenchrow{OCRv2}{46.00}{48.15}{47.91}{47.49}{49.24}{-0.24}{+1.75}
\midrule
\catrow{Detection and referring-expression grounding}{15.29}{46.21}{47.71}{46.15}{45.89}{+1.50}{-0.26}
\benchrow{LVIS}{14.79}{43.93}{46.74}{43.94}{43.10}{+2.81}{-0.84}
\benchrow{RefCOCOg\_test}{21.90}{58.49}{60.22}{60.27}{61.42}{+1.73}{+1.15}
\lastbenchrow{COCO}{9.19}{36.22}{36.17}{34.24}{33.14}{-0.05}{-1.10}
\midrule
\catrow{GUI grounding}{32.45}{53.19}{58.87}{57.98}{61.70}{+5.68}{+3.72}
\lastbenchrow{OSWorld-G}{32.45}{53.19}{58.87}{57.98}{61.70}{+5.68}{+3.72}
\midrule
\textbf{Mean of category means} & \textcolor{refcol}{\meannum{52.56}} & \meannum{59.00} & \meannum{\textbf{60.24}} & \meannum{59.62} & \meannum{\textbf{60.42}} & \sbar{+1.24} & \sbar{+0.80} \\
\bottomrule
\end{tabular}
\end{table}

\begin{figure}[t]
\centering
\includegraphics[width=\linewidth]{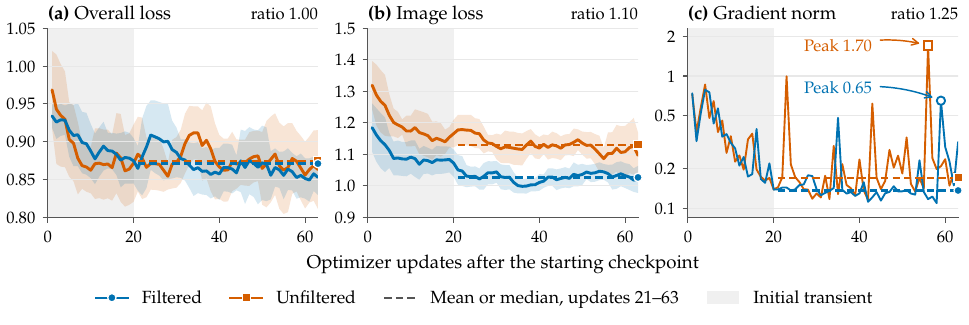}
\caption{Training diagnostics for the Filtered and Unfiltered arms show lower mean image loss and a lower median logged gradient norm under filtering. Panels show (a) overall training loss, (b) image loss, and (c) logged gradient norm on a logarithmic scale. Loss curves plot 7-update moving averages with $\pm 1$ standard-deviation bands. Dashed lines mark each arm's mean in (a)--(b) and median in (c) after the shaded initial transient (updates 21--63). The ratio above each panel divides the Unfiltered value by the Filtered value.}\label{fig:diagnostics}
\end{figure}

\para{Training diagnostics.} The Filtered arm has lower mean overall and image losses (Figure~\ref{fig:diagnostics}). After the initial transient, the Unfiltered arm's mean overall loss is about 0.4\% higher and its image loss stays about 10\% higher. Note that the comparison between the training losses on the image domain is just a diagnostic, because the filtered arm trains on a different distribution of image samples. The Filtered arm also has a lower median logged gradient norm, and a smaller largest observed gradient-norm spike. The overall-loss difference is small, and the largest gradient-norm spikes are not statistically separated in these single runs (Appendix~\ref{app:training}).

\begin{takeaway}
\textbf{Finding 3 (Filtered midtraining accelerates learning on image benchmarks).}
Filtering image data to a quarter improves the mean of eight category scores on 20 image benchmarks at every measured update on MM-35B-A3B, with an estimated $1.7\times$ reduction in updates from the fitted learning curve. Over updates 21--63, the Filtered arm has lower mean image loss and a lower median logged gradient norm.
\end{takeaway}

\subsection{Stability across checkpoints and offline selection}\label{sec:checkpoint}
\begin{figure}[t]
\centering
\includegraphics[width=\linewidth]{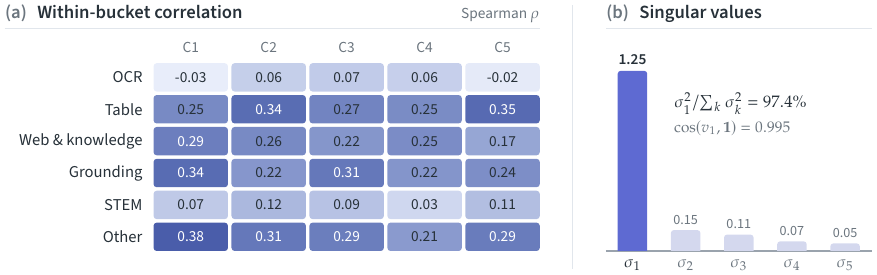}
\caption{The broad content-group profile of the influence score is similar across checkpoints. (a) Mean within-bucket correctness correlation for six content groups across five chronological checkpoints (C1--C5) of unfiltered midtraining, averaged with equal weight per bucket. (b) Singular values of this $6 \times 5$ matrix. The first singular component captures 97.4\% of the squared Frobenius norm. Its right singular vector has cosine $0.995$ with the all-ones vector, indicating a broadly stable profile despite fluctuations within individual groups (Appendix~\ref{app:content-matrix}).}\label{fig:content-spectrum}
\end{figure}

We test whether the influence score's ability to distinguish useful samples is stable across scoring checkpoints during midtraining. The study uses five checkpoints from unfiltered midtraining, labelled C1--C5 in chronological order. We score the same candidate samples at every checkpoint. The judge grades and reference pairs stay fixed throughout, and bucket membership is fixed as well. Figure~\ref{fig:content-spectrum}a gives each content group's mean within-bucket correctness correlation at every checkpoint, with equal weight per bucket. The broad profile remains similar across checkpoints, with OCR and STEM generally weaker than the other groups. Individual groups fluctuate, and OCR crosses zero. This comparison measures agreement with judge labels; it does not establish that individual sample rankings remain unchanged.

\para{Offline scoring.} Unlike online methods such as GREATS~\citep{wang2024greats} and OPUS~\citep{wang2026opus} that rescore batches at every training step, our pipeline scores the pool offline once before midtraining, following the single-pass setup of LESS~\citep{xia2024less}. Figure~\ref{fig:content-spectrum} shows broadly similar content-group correlations across five checkpoints, although individual groups fluctuate. We have not measured the downstream benefit of rescoring. Scoring once produces a fixed filtered dataset that can be reused across training runs, schedules and ablations without repeating gradient computation. Offline scoring also permits a judge-label check before training. By measuring the correlation between the offline influence score and external judge ratings inside each bucket, we verify that the signal tracks sample correctness (Figure~\ref{fig:judges}), leave buckets with negative point estimates unranked, such as empty-prompt web text (\S\ref{sec:bucketing}), and diagnose categories with weaker gains such as STEM and math (\S\ref{sec:efficiency}). Offline selection assumes the scoring checkpoint stays representative over the training horizon. For much longer runs, periodic rescoring may become useful (\S\ref{sec:conclusion}).

\para{No warmup stage needed compared to LESS.} LESS~\citep{xia2024less} starts from a base model for instruction tuning, so it runs a warmup stage to adapt the model and initialize Adam optimizer states across multiple checkpoints. In multimodal midtraining, our starting checkpoint has already completed multimodal pretraining and carries its saved AdamW optimizer states. We therefore score directly at the starting checkpoint with no warmup run and no multi-checkpoint scoring, saving extra compute.

\begin{takeaway}
\textbf{Finding 4 (Content-group correlations remain broadly similar across checkpoints).}
The broad content-group quality profile varies modestly across unfiltered midtraining, although individual groups fluctuate. Our training runs use scores computed once at the starting checkpoint. The checkpoint study does not compare downstream training under fixed scores and repeated rescoring.
\end{takeaway}

\section{Additional ablation on a dense model}\label{sec:eightb}
In the previous training, we use the MoE model. For this ablation study, to save compute as well as testing over wider architectural choices, we use MM-8B, a smaller dense model built from Qwen3-8B-Base~\citep{yang2025qwen3} by the same multimodal pretraining stage.

\para{Contrastive reference improves wrong-label detection.} We compare the contrastive reference $q_\Delta$ with the correct-answer reference $q_+$ on the dense model. 
Here, the model we use for the influence score study is the dense model at the final checkpoint of the first multimodal pretraining stage.
We measure how well each reference's influence score separates audited clean samples from wrong-label samples. The two labels grade target correctness, as the judges do in Figure~\ref{fig:judges}. The measure is the area under the curve (AUC), the probability that a clean sample scores above a wrong-label sample from the same subset of pretraining data.
The contrastive reference provides a consistently stronger signal: it beats $q_+$ in all eight subsets (Table~\ref{tab:auc}), raising the mean AUC from 0.467 to 0.585 (see Appendix~\ref{app:auc} for setup details and paired bootstrap intervals).
In a separate judge evaluation on the same model, mean judged correctness also rises from 0.61 in the lowest IS decile to 0.77 in the highest.

\begin{table}[t]
\centering\small
\caption{AUC for separating clean from wrong-label samples by IS on the dense model, at the checkpoint that ends its multimodal pretraining stage, in eight subsets of its multimodal pretraining data. The two rows score the same samples against references built by one rule (Appendix~\ref{app:auc}), from $q_\Delta$ or from $q_+$. Mean averages the eight AUCs with equal weight, and 0.5 is chance. GUI is graphical user interface; OCR is optical character recognition; STEM is science, technology, engineering and mathematics.}\label{tab:auc}
\begin{tabular}{@{}lrrrrrrrr|r@{}}
\toprule
Reference & chart & grounding & GUI & knowledge & OCR & reasoning & STEM & web & mean \\
\midrule
$q_\Delta$ & 0.588 & 0.643 & 0.529 & 0.665 & 0.584 & 0.521 & 0.538 & 0.614 & 0.585 \\
$q_+$ & 0.522 & 0.530 & 0.460 & 0.335 & 0.410 & 0.501 & 0.515 & 0.460 & 0.467 \\
\bottomrule
\end{tabular}
\end{table}

\para{Filtering lowers benchmark perplexity on the dense model.} The filtered runs have lower mean benchmark perplexity over the shared update counts.
We train the dense model from the checkpoint of the AUC study. The Unfiltered arm trains on all of the midtraining data. The two Filtered arms keep a share $\alpha$ of the data, with $\alpha = 0.5$ and $\alpha = 0.25$. In each of the eight subsets of Table~\ref{tab:auc}, they keep the samples ranked highest by their influence score; the rest of the data is subsampled at random. 
We average answer perplexity over 12 update counts shared by all three arms, from 10 to 120 updates (Table~\ref{tab:eightb-category-ppl}). The benchmarks are held out from training. Averaged over categories, perplexity falls as $\alpha$ shrinks. Against the Unfiltered arm, it is about 4\% lower at $\alpha = 0.5$ and 9\% lower at $\alpha = 0.25$ on the image categories. Note that we didn't apply influence score filtering to the video categories, but we still observe 4\% and 5\% lower perplexity on them on the filtered arm. This is consistent with earlier work, where better image training also improves video understanding in multimodal language models~\citep{lin2024videollava,li2024llavaonevision,zhang2025videollama3}.

\begin{takeaway}
\textbf{Finding 5 (The dense-model runs also have lower mean image perplexity).}
On MM-8B, the contrastive reference consistently improves clean-versus-wrong-label separation across all eight subsets. Across the shared update counts, image benchmark perplexity is about 4\% lower at $\alpha = 0.5$ and 9\% lower at $\alpha = 0.25$. Video benchmark perplexity is also lower.
\end{takeaway}

\para{Limits of the comparison.} The perplexity gap is concentrated: fine-grained perception alone supplies about two thirds of the image gap at $\alpha = 0.25$. The $\alpha = 0.25$ arm's data also leaves out the pool of object and point-marker samples, so that arm differs from the other two by this exclusion as well as by its filter fraction. Each arm is one training run. Evaluation sequence packing also differs between arms, so matched update counts do not make their evaluations identical.

\begin{table}[t]
\centering\small
\caption{Benchmark perplexity of the dense model's three midtraining arms by task category, averaged over 12 shared update counts from 10 to 120. The Unfiltered arm trains on the full midtraining data. The Filtered arms keep 50\% ($\alpha = 0.5$) or 25\% ($\alpha = 0.25$) of the data under the same scheme as the MoE arm, keeping the top-$\alpha$ samples by influence score within each scored image subset and randomly subsampling the rest. At each update, each category averages its $n$ benchmark entries with equal weight; the table then averages these values across updates. Shaded rows average the categories beneath them. Bold marks the lowest perplexity in each row (lower is better). The first seven categories follow Table~\ref{tab:control} with its two grounding categories joined.}\label{tab:eightb-category-ppl}
\begin{tabular}{lrrrr}
\toprule
Domain and task category & $n$ & Unfiltered & Filtered $\alpha=0.5$ & Filtered $\alpha=0.25$ \\
\midrule
\rowcolor{grouprow}\itshape Image mean & 10 & 8.948 & 8.548 & \textbf{8.145} \\
\quad Fine-grained perception and visual search & 6 & 21.550 & 18.462 & \textbf{16.099} \\
\quad General visual understanding & 4 & 13.401 & 12.198 & \textbf{11.780} \\
\quad Spatial and compositional reasoning & 3 & 14.200 & 14.110 & \textbf{13.044} \\
\quad Visual math and diagram reasoning & 3 & \textbf{15.241} & 16.372 & 15.913 \\
\quad Knowledge grounded in images & 4 & 13.123 & 11.860 & \textbf{11.676} \\
\quad OCR and text understanding & 5 & 1.331 & \textbf{1.326} & 1.327 \\
\quad Object detection and grounding & 8 & \textbf{3.407} & 3.528 & 3.577 \\
\quad Document parsing & 3 & 2.347 & 2.326 & \textbf{2.318} \\
\quad Chart understanding and reasoning & 2 & \textbf{3.523} & 3.929 & 4.350 \\
\quad Visual coding & 1 & \textbf{1.361} & 1.367 & 1.365 \\
\addlinespace[2pt]
\rowcolor{grouprow}\itshape Video mean & 2 & 19.381 & 18.534 & \textbf{18.421} \\
\quad Video understanding and reasoning & 2 & 14.180 & 13.363 & \textbf{13.255} \\
\quad Audio-video understanding & 3 & 24.583 & 23.705 & \textbf{23.587} \\
\bottomrule
\end{tabular}
\end{table}

\section{Conclusion}\label{sec:conclusion}
This paper shows that influence-based data selection can accelerate multimodal midtraining once two challenges are resolved. First, direct reference scores correlate negatively with judged correctness. The contrastive reference retains 2.1\% of the direct reference's squared norm, consistent with cancellation of a large shared component. Second, influence scores sit at different levels across task categories, so a single ranking over all samples distorts the data composition and leaves low-scoring categories nearly unselected. We address the first challenge with a \emph{contrastive reference gradient} ($q_\Delta = q_+ - q_-$) that subtracts a corrupted-answer gradient sharing the same media, prompt and format, cancelling the shared component under the bias model. Its negative is proportional to the GRPO ascent direction under Lemma~\ref{lem:grpo}. We address the second challenge with \emph{bucketed filtering}, which ranks samples inside each validated task-category bucket and keeps the same token share from every bucket. Content-group correlations remain broadly similar across checkpoints, although individual groups fluctuate. We score once offline and check the scores against judge ratings before training.

Together, these two techniques turn influence scoring into an effective filter for multimodal midtraining. Contrasting answers flips the correlation with judge ratings from negative to positive across all six multimodal domains, and ranking inside buckets further strengthens quality agreement while preserving task balance. On MM-35B-A3B, filtering the image data to a quarter improves the mean of eight category scores across 20 image benchmarks at every measured update, with the fitted unfiltered curve requiring roughly $1.7\times$ as many updates to reach the filtered 60-update score. Supporting ablations on MM-8B further confirm that keeping the top half and top quarter lowers image benchmark perplexity by about 4\% and 9\%, respectively, with gains also transferring to held-out video categories.

Our current midtraining experiments apply influence filtering to image data alone. The main score comparison uses image benchmarks; the dense-model study also reports video perplexity. Extending bucketed filtering to video, audio and interleaved video data remains an open problem, as variation in video length and sequence structure can make influence scores incomparable across samples and complicate how buckets should be defined. Extending offline filtering to much longer training horizons is another open direction. Although Figure~\ref{fig:content-spectrum} shows broadly similar content-group correlations across the checkpoints studied, curriculum effects may emerge over longer training. Splitting the midtraining data into stages and periodically rescoring each stage with the latest checkpoint is a promising way to adapt the filter as the model evolves.

\bibliographystyle{plainnat}
\bibliography{references}

\begin{thebibliography}{65}
\providecommand{\natexlab}[1]{#1}
\providecommand{\url}[1]{\texttt{#1}}
\expandafter\ifx\csname urlstyle\endcsname\relax
  \providecommand{\doi}[1]{doi: #1}\else
  \providecommand{\doi}{doi: \begingroup \urlstyle{rm}\Url}\fi

\bibitem[Abbas et~al.(2023)Abbas, Tirumala, Simig, Ganguli, and
  Morcos]{abbas2023semdedup}
Amro Abbas, Kushal Tirumala, D{\'a}niel Simig, Surya Ganguli, and Ari~S.
  Morcos.
\newblock {SemDeDup}: Data-efficient learning at web-scale through semantic
  deduplication.
\newblock \emph{arXiv preprint arXiv:2303.09540}, 2023.

\bibitem[Chen et~al.(2024{\natexlab{a}})Chen, Wu, Chen, Liu, He, Xiong, Liu,
  Guo, and Huang]{chen2024selffilter}
Ruibo Chen, Yihan Wu, Lichang Chen, Guodong Liu, Qi~He, Tianyi Xiong, Chenxi
  Liu, Junfeng Guo, and Heng Huang.
\newblock Your vision-language model itself is a strong filter: Towards
  high-quality instruction tuning with data selection.
\newblock In \emph{Findings of the Association for Computational Linguistics:
  ACL 2024}, pages 4156--4172, 2024{\natexlab{a}}.

\bibitem[Chen et~al.(2024{\natexlab{b}})Chen, Wang, Cao, Liu, Gao, Cui, Zhu,
  Ye, et~al.]{chen2024internvl25}
Zhe Chen, Weiyun Wang, Yue Cao, Yangzhou Liu, Zhangwei Gao, Erfei Cui, Jinguo
  Zhu, Shenglong Ye, et~al.
\newblock Expanding performance boundaries of open-source multimodal models
  with model, data, and test-time scaling.
\newblock \emph{arXiv preprint arXiv:2412.05271}, 2024{\natexlab{b}}.

\bibitem[Choe et~al.(2025)Choe, Ahn, Bae, Zhao, Chung, Pratapa, Neiswanger,
  Strubell, Mitamura, Schneider, Hovy, Grosse, and Xing]{choe2025logra}
Sang~Keun Choe, Hwijeen Ahn, Juhan Bae, Kewen Zhao, Youngseog Chung, Adithya
  Pratapa, Willie Neiswanger, Emma Strubell, Teruko Mitamura, Jeff Schneider,
  Eduard Hovy, Roger Grosse, and Eric Xing.
\newblock What is your data worth to {GPT}? {LLM}-scale data valuation with
  influence functions.
\newblock In \emph{Advances in Neural Information Processing Systems},
  volume~38, 2025.

\bibitem[Coalson et~al.(2025)Coalson, Bae, Carlini, and
  Hong]{coalson2025ifguide}
Zachary Coalson, Juhan Bae, Nicholas Carlini, and Sanghyun Hong.
\newblock {IF-GUIDE}: Influence function-guided detoxification of {LLMs}.
\newblock In \emph{Advances in Neural Information Processing Systems},
  volume~38, 2025.
\newblock arXiv:2506.01790.

\bibitem[Dai et~al.(2025)Dai, Zhang, Ma, and Peng]{dai2025bids}
Qirun Dai, Dylan Zhang, Jiaqi~W. Ma, and Hao Peng.
\newblock Improving influence-based instruction tuning data selection for
  balanced learning of diverse capabilities.
\newblock \emph{arXiv preprint arXiv:2501.12147}, 2025.

\bibitem[Dai et~al.(2024)Dai, Lee, Wang, Yang, Liu, Barker, Rintamaki, Shoeybi,
  et~al.]{dai2024nvlm}
Wenliang Dai, Nayeon Lee, Boxin Wang, Zhuolin Yang, Zihan Liu, Jon Barker,
  Tuomas Rintamaki, Mohammad Shoeybi, et~al.
\newblock {NVLM}: Open frontier-class multimodal {LLMs}.
\newblock \emph{arXiv preprint arXiv:2409.11402}, 2024.

\bibitem[Diao et~al.(2025)Diao, Yang, Fu, Dong, Su, Kliegl, Chen, Belcak,
  Suhara, Yin, Patwary, Lin, Kautz, and Molchanov]{diao2025climb}
Shizhe Diao, Yu~Yang, Yonggan Fu, Xin Dong, Dan Su, Markus Kliegl, Zijia Chen,
  Peter Belcak, Yoshi Suhara, Hongxu Yin, Mostofa Patwary, Yingyan Lin, Jan
  Kautz, and Pavlo Molchanov.
\newblock {CLIMB}: {CLustering}-based iterative data mixture bootstrapping for
  language model pre-training.
\newblock \emph{arXiv preprint arXiv:2504.13161}, 2025.

\bibitem[Ding et~al.(2026)Ding, Zhang, Wang, and Hu]{ding2026inrunadam}
Meng Ding, Zeqing Zhang, Di~Wang, and Lijie Hu.
\newblock In-run data {Shapley} for {Adam} optimizer.
\newblock \emph{arXiv preprint arXiv:2602.00329}, 2026.

\bibitem[Engstrom et~al.(2024)Engstrom, Feldmann, and Madry]{engstrom2024dsdm}
Logan Engstrom, Axel Feldmann, and Aleksander Madry.
\newblock {DsDm}: Model-aware dataset selection with datamodels.
\newblock In \emph{Proceedings of the 41st International Conference on Machine
  Learning}, volume 235 of \emph{Proceedings of Machine Learning Research},
  pages 12491--12526, 2024.

\bibitem[Fang et~al.(2024)Fang, Jose, Jain, Schmidt, Toshev, and
  Shankar]{fang2024dfn}
Alex Fang, Albin~Madappally Jose, Amit Jain, Ludwig Schmidt, Alexander~T.
  Toshev, and Vaishaal Shankar.
\newblock Data filtering networks.
\newblock In \emph{International Conference on Learning Representations}, 2024.

\bibitem[Gadre et~al.(2023)Gadre, Ilharco, Fang, Hayase, Smyrnis, Nguyen,
  Marten, Wortsman, et~al.]{gadre2023datacomp}
Samir~Yitzhak Gadre, Gabriel Ilharco, Alex Fang, Jonathan Hayase, Georgios
  Smyrnis, Thao Nguyen, Ryan Marten, Mitchell Wortsman, et~al.
\newblock {DataComp}: In search of the next generation of multimodal datasets.
\newblock In \emph{Advances in Neural Information Processing Systems},
  volume~36, 2023.

\bibitem[Grosse et~al.(2023)Grosse, Bae, Anil, Elhage, Tamkin, Tajdini,
  Steiner, Li, Durmus, Perez, Hubinger, Luko{\v{s}}i{\=u}t{\.e}, Nguyen,
  Joseph, McCandlish, Kaplan, and Bowman]{grosse2023studying}
Roger Grosse, Juhan Bae, Cem Anil, Nelson Elhage, Alex Tamkin, Amirhossein
  Tajdini, Benoit Steiner, Dustin Li, Esin Durmus, Ethan Perez, Evan Hubinger,
  Kamil{\.e} Luko{\v{s}}i{\=u}t{\.e}, Karina Nguyen, Nicholas Joseph, Sam
  McCandlish, Jared Kaplan, and Samuel~R. Bowman.
\newblock Studying large language model generalization with influence
  functions.
\newblock \emph{arXiv preprint arXiv:2308.03296}, 2023.

\bibitem[Gu et~al.(2026)Gu, Pang, and Shen]{gu2026ciga}
Jia Gu, Liang Pang, and Huawei Shen.
\newblock Robust {LLM} data selection via content-invariant gradient
  attribution.
\newblock \emph{arXiv preprint arXiv:2610.36755}, 2026.

\bibitem[He et~al.(2024)He, Xia, and Henderson]{he2024what}
Luxi He, Mengzhou Xia, and Peter Henderson.
\newblock What is in your safe data? identifying benign data that breaks
  safety.
\newblock In \emph{First Conference on Language Modeling}, 2024.

\bibitem[Hu et~al.(2024)Hu, Tu, Han, He, Cui, Long, Zheng, Fang, Huang, Zhao,
  et~al.]{hu2024minicpm}
Shengding Hu, Yuge Tu, Xu~Han, Chaoqun He, Ganqu Cui, Xiang Long, Zhi Zheng,
  Yewei Fang, Yuxiang Huang, Weilin Zhao, et~al.
\newblock {MiniCPM}: Unveiling the potential of small language models with
  scalable training strategies.
\newblock In \emph{First Conference on Language Modeling}, 2024.

\bibitem[Ivison et~al.(2025)Ivison, Zhang, Brahman, Koh, and
  Dasigi]{ivison2025largescale}
Hamish Ivison, Muru Zhang, Faeze Brahman, Pang~Wei Koh, and Pradeep Dasigi.
\newblock Large-scale data selection for instruction tuning.
\newblock \emph{arXiv preprint arXiv:2503.01807}, 2025.

\bibitem[{Kimi Team} et~al.(2025){Kimi Team}, Du, Yin, Xing,
  et~al.]{kimi2025kimivl}
{Kimi Team}, Angang Du, Bohong Yin, Bowei Xing, et~al.
\newblock {Kimi-VL} technical report.
\newblock \emph{arXiv preprint arXiv:2504.07491}, 2025.

\bibitem[Koh and Liang(2017)]{koh2017influence}
Pang~Wei Koh and Percy Liang.
\newblock Understanding black-box predictions via influence functions.
\newblock In \emph{Proceedings of the 34th International Conference on Machine
  Learning}, volume~70 of \emph{Proceedings of Machine Learning Research},
  pages 1885--1894, 2017.

\bibitem[Kwon et~al.(2024)Kwon, Wu, Wu, and Zou]{kwon2024datainf}
Yongchan Kwon, Eric Wu, Kevin Wu, and James Zou.
\newblock {DataInf}: Efficiently estimating data influence in {LoRA}-tuned
  {LLMs} and diffusion models.
\newblock In \emph{International Conference on Learning Representations}, 2024.

\bibitem[Lee et~al.(2024)Lee, Li, and Hwang]{lee2024coincide}
Jaewoo Lee, Boyang Li, and Sung~Ju Hwang.
\newblock Concept-skill transferability-based data selection for large
  vision-language models.
\newblock In \emph{Proceedings of the 2024 Conference on Empirical Methods in
  Natural Language Processing}, pages 5060--5080, 2024.
\newblock \doi{10.18653/v1/2024.emnlp-main.291}.

\bibitem[Li et~al.(2025)Li, Zhang, Guo, Zhang, Li, Zhang, Zhang, Zhang, Li,
  Liu, and Li]{li2024llavaonevision}
Bo~Li, Yuanhan Zhang, Dong Guo, Renrui Zhang, Feng Li, Hao Zhang, Kaichen
  Zhang, Peiyuan Zhang, Yanwei Li, Ziwei Liu, and Chunyuan Li.
\newblock {LLaVA-OneVision}: Easy visual task transfer.
\newblock \emph{Transactions on Machine Learning Research}, 2025.

\bibitem[Lin et~al.(2024{\natexlab{a}})Lin, Ye, Zhu, Cui, Ning, Jin, and
  Yuan]{lin2024videollava}
Bin Lin, Yang Ye, Bin Zhu, Jiaxi Cui, Munan Ning, Peng Jin, and Li~Yuan.
\newblock Video-{LLaVA}: Learning united visual representation by alignment
  before projection.
\newblock In \emph{Proceedings of the 2024 Conference on Empirical Methods in
  Natural Language Processing}, pages 5971--5984, 2024{\natexlab{a}}.

\bibitem[Lin et~al.(2026)Lin, Chen, Liu, and Shao]{lin2026prism}
Qihao Lin, Guanxu Chen, Dongrui Liu, and Jing Shao.
\newblock {PRISM}: Preference-aware influence function based data selection
  method for efficient fine-tuning.
\newblock In \emph{Proceedings of the 2026 Conference on Empirical Methods in
  Natural Language Processing}, 2026.

\bibitem[Lin et~al.(2024{\natexlab{b}})Lin, Gou, Gong, Liu, Shen, Xu, Lin,
  Yang, Jiao, Duan, and Chen]{lin2024rho1}
Zhenghao Lin, Zhibin Gou, Yeyun Gong, Xiao Liu, Yelong Shen, Ruochen Xu, Chen
  Lin, Yujiu Yang, Jian Jiao, Nan Duan, and Weizhu Chen.
\newblock Not all tokens are what you need for pretraining.
\newblock In \emph{Advances in Neural Information Processing Systems},
  volume~37, 2024{\natexlab{b}}.

\bibitem[Liu et~al.(2025{\natexlab{a}})Liu, Zheng, Muennighoff, Zeng, Dou,
  Pang, Jiang, and Lin]{liu2025regmix}
Qian Liu, Xiaosen Zheng, Niklas Muennighoff, Guangtao Zeng, Longxu Dou, Tianyu
  Pang, Jing Jiang, and Min Lin.
\newblock {RegMix}: Data mixture as regression for language model pre-training.
\newblock In \emph{International Conference on Learning Representations},
  2025{\natexlab{a}}.

\bibitem[Liu et~al.(2025{\natexlab{b}})Liu, Zhou, Zhao, Gao, Li, and
  Wen]{liu2024tive}
Zikang Liu, Kun Zhou, Wayne~Xin Zhao, Dawei Gao, Yaliang Li, and Ji-Rong Wen.
\newblock Less is more: High-value data selection for visual instruction
  tuning.
\newblock In \emph{Proceedings of the 33rd ACM International Conference on
  Multimedia}, pages 3712--3721, 2025{\natexlab{b}}.

\bibitem[Loshchilov and Hutter(2019)]{loshchilov2019adamw}
Ilya Loshchilov and Frank Hutter.
\newblock Decoupled weight decay regularization.
\newblock In \emph{International Conference on Learning Representations}, 2019.

\bibitem[Lyu et~al.(2026)Lyu, Li, Zhong, Chen, Han, Ding, and Yang]{lyu2026ssr}
Mengyao Lyu, Yan Li, Huasong Zhong, Hui Chen, Jungong Han, Guiguang Ding, and
  Zhenheng Yang.
\newblock An embarrassingly simple data selection strategy for million-scale
  multi-modal instruction-tuning.
\newblock In \emph{Proceedings of the 2026 Conference on Empirical Methods in
  Natural Language Processing}, 2026.
\newblock arXiv:2503.13383.

\bibitem[Maharana et~al.(2023)Maharana, Yadav, and
  Bansal]{maharana2023d2pruning}
Adyasha Maharana, Prateek Yadav, and Mohit Bansal.
\newblock {D2} pruning: Message passing for balancing diversity and difficulty
  in data pruning.
\newblock \emph{arXiv preprint arXiv:2310.07931}, 2023.

\bibitem[Mo et~al.(2025)Mo, Shi, Weng, Zhou, Liu, Zhang, and
  Zeng]{mo2025midtrainingsurvey}
Kaixiang Mo, Yuxin Shi, Weiwei Weng, Zhiqiang Zhou, Shuman Liu, Haibo Zhang,
  and Anxiang Zeng.
\newblock Mid-training of large language models: A survey.
\newblock \emph{arXiv preprint arXiv:2510.06826}, 2025.

\bibitem[Naharas et~al.(2026)Naharas, Nguyen, Bulut, Bateni, Mirrokni, and
  Mirzasoleiman]{naharas2025xmas}
Nilay Naharas, Dang Nguyen, Neslihan Bulut, Mohammadhossein Bateni, Vahab
  Mirrokni, and Baharan Mirzasoleiman.
\newblock Data selection for fine-tuning vision language models via cross modal
  alignment trajectories.
\newblock In \emph{Proceedings of the 43rd International Conference on Machine
  Learning}, 2026.

\bibitem[Park et~al.(2023)Park, Georgiev, Ilyas, Leclerc, and
  Madry]{park2023trak}
Sung~Min Park, Kristian Georgiev, Andrew Ilyas, Guillaume Leclerc, and
  Aleksander Madry.
\newblock {TRAK}: Attributing model behavior at scale.
\newblock In \emph{Proceedings of the 40th International Conference on Machine
  Learning}, volume 202 of \emph{Proceedings of Machine Learning Research},
  pages 27074--27113, 2023.

\bibitem[Paul et~al.(2021)Paul, Ganguli, and Dziugaite]{paul2021datadiet}
Mansheej Paul, Surya Ganguli, and Gintare~Karolina Dziugaite.
\newblock Deep learning on a data diet: Finding important examples early in
  training.
\newblock In \emph{Advances in Neural Information Processing Systems},
  volume~34, 2021.

\bibitem[Pruthi et~al.(2020)Pruthi, Liu, Kale, and
  Sundararajan]{pruthi2020tracin}
Garima Pruthi, Frederick Liu, Satyen Kale, and Mukund Sundararajan.
\newblock Estimating training data influence by tracing gradient descent.
\newblock In \emph{Advances in Neural Information Processing Systems},
  volume~33, 2020.

\bibitem[{Qwen Team}(2026)]{qwen2026qwen35}
{Qwen Team}.
\newblock {Qwen3.5}: Towards native multimodal agents, February 2026.
\newblock URL \url{https://qwen.ai/blog?id=qwen3.5}.

\bibitem[Rafailov et~al.(2023)Rafailov, Sharma, Mitchell, Ermon, Manning, and
  Finn]{rafailov2023dpo}
Rafael Rafailov, Archit Sharma, Eric Mitchell, Stefano Ermon, Christopher~D.
  Manning, and Chelsea Finn.
\newblock Direct preference optimization: Your language model is secretly a
  reward model.
\newblock In \emph{Advances in Neural Information Processing Systems},
  volume~36, 2023.

\bibitem[Safaei et~al.(2025)Safaei, Siddiqui, Xu, Patel, and
  Lo]{safaei2025presel}
Bardia Safaei, Faizan Siddiqui, Jiacong Xu, Vishal~M. Patel, and Shao-Yuan Lo.
\newblock Filter images first, generate instructions later: Pre-instruction
  data selection for visual instruction tuning.
\newblock In \emph{Proceedings of the IEEE/CVF Conference on Computer Vision
  and Pattern Recognition}, 2025.

\bibitem[Shao et~al.(2024)Shao, Wang, Zhu, Xu, Song, Zhang, Li, Wu, and
  Guo]{shao2024deepseekmath}
Zhihong Shao, Peiyi Wang, Qihao Zhu, Runxin Xu, Junxiao Song, Mingchuan Zhang,
  Y.~K. Li, Y.~Wu, and Daya Guo.
\newblock {DeepSeekMath}: Pushing the limits of mathematical reasoning in open
  language models.
\newblock \emph{arXiv preprint arXiv:2402.03300}, 2024.

\bibitem[Shum et~al.(2025)Shum, Huang, Zou, Ding, Liao, Chen, Liu, and
  He]{shum2025preselect}
Kashun Shum, Yuzhen Huang, Hongjian Zou, Qi~Ding, Yixuan Liao, Xiaoxin Chen,
  Qian Liu, and Junxian He.
\newblock Predictive data selection: The data that predicts is the data that
  teaches.
\newblock In \emph{Proceedings of the 42nd International Conference on Machine
  Learning}, 2025.
\newblock arXiv:2503.00808.

\bibitem[{Team OLMo} et~al.(2025){Team OLMo}, Walsh, Soldaini, Groeneveld, Lo,
  Arora, Bhagia, Gu, et~al.]{olmo2025olmo2}
{Team OLMo}, Pete Walsh, Luca Soldaini, Dirk Groeneveld, Kyle Lo, Shane Arora,
  Akshita Bhagia, Yuling Gu, et~al.
\newblock 2 {OLMo} 2 furious.
\newblock \emph{arXiv preprint arXiv:2501.00656}, 2025.

\bibitem[Tong et~al.(2024)Tong, Brown, Wu, Woo, Middepogu, Akula, Yang, Yang,
  et~al.]{tong2024cambrian}
Shengbang Tong, Ellis Brown, Penghao Wu, Sanghyun Woo, Manoj Middepogu,
  Sai~Charitha Akula, Jihan Yang, Shusheng Yang, et~al.
\newblock Cambrian-1: A fully open, vision-centric exploration of multimodal
  {LLMs}.
\newblock In \emph{Advances in Neural Information Processing Systems},
  volume~37, 2024.

\bibitem[Tu et~al.(2025)Tu, Zhang, Weng, Li, Zhang, Bai, Yan, Wang, and
  Cai]{tu2025midtrainingsurvey}
Chengying Tu, Xuemiao Zhang, Rongxiang Weng, Rumei Li, Chen Zhang, Yang Bai,
  Hongfei Yan, Jingang Wang, and Xunliang Cai.
\newblock A survey on {LLM} mid-training.
\newblock \emph{arXiv preprint arXiv:2510.23081}, 2025.

\bibitem[Wang et~al.(2024{\natexlab{a}})Wang, Wu, Song, Mittal, and
  Jia]{wang2024greats}
Jiachen~T. Wang, Tong Wu, Dawn Song, Prateek Mittal, and Ruoxi Jia.
\newblock {GREATS}: Online selection of high-quality data for {LLM} training in
  every iteration.
\newblock In \emph{Advances in Neural Information Processing Systems},
  volume~37, 2024{\natexlab{a}}.

\bibitem[Wang et~al.(2025)Wang, Mittal, Song, and Jia]{wang2025inrun}
Jiachen~T. Wang, Prateek Mittal, Dawn Song, and Ruoxi Jia.
\newblock Data {Shapley} in one training run.
\newblock In \emph{International Conference on Learning Representations}, 2025.
\newblock arXiv:2406.11011.

\bibitem[Wang et~al.(2024{\natexlab{b}})Wang, Bai, Tan, Wang, Fan, Bai, Chen,
  Liu, et~al.]{wang2024qwen2vl}
Peng Wang, Shuai Bai, Sinan Tan, Shijie Wang, Zhihao Fan, Jinze Bai, Keqin
  Chen, Xuejing Liu, et~al.
\newblock {Qwen2-VL}: Enhancing vision-language model's perception of the world
  at any resolution.
\newblock \emph{arXiv preprint arXiv:2409.12191}, 2024{\natexlab{b}}.

\bibitem[Wang et~al.(2026)Wang, Ouyang, Xu, Hu, Liu, Chen, Zhang, Zheng, Yang,
  Ren, Liu, and Zhang]{wang2026opus}
Shaobo Wang, Xuan Ouyang, Tianyi Xu, Yuzheng Hu, Jialin Liu, Guo Chen, Tianyu
  Zhang, Junhao Zheng, Kexin Yang, Xingzhang Ren, Dayiheng Liu, and Linfeng
  Zhang.
\newblock {OPUS}: Towards efficient and principled data selection in large
  language model pre-training in every iteration.
\newblock In \emph{Proceedings of the 43rd International Conference on Machine
  Learning}, 2026.
\newblock arXiv:2602.05400.

\bibitem[Wettig et~al.(2024)Wettig, Gupta, Malik, and Chen]{wettig2024qurating}
Alexander Wettig, Aatmik Gupta, Saumya Malik, and Danqi Chen.
\newblock {QuRating}: Selecting high-quality data for training language models.
\newblock In \emph{Proceedings of the 41st International Conference on Machine
  Learning}, volume 235 of \emph{Proceedings of Machine Learning Research},
  pages 52915--52971, 2024.

\bibitem[Wu et~al.(2025{\natexlab{a}})Wu, Xia, Shao, Deng, Koh, and
  Russakovsky]{wu2024icons}
Xindi Wu, Mengzhou Xia, Rulin Shao, Zhiwei Deng, Pang~Wei Koh, and Olga
  Russakovsky.
\newblock {ICONS}: Influence consensus for vision-language data selection.
\newblock \emph{arXiv preprint arXiv:2501.00654}, 2025{\natexlab{a}}.

\bibitem[Wu et~al.(2025{\natexlab{b}})Wu, Zhang, Jiao, Ma, Liu, Yu, Zhang, Yu,
  and Xu]{wu2025rose}
Yang Wu, Huayi Zhang, Yizheng Jiao, Lin Ma, Xiaozhong Liu, Jinhong Yu, Dongyu
  Zhang, Dezhi Yu, and Wei Xu.
\newblock {ROSE}: A reward-oriented data selection framework for {LLM}
  task-specific instruction tuning.
\newblock In \emph{Findings of the Association for Computational Linguistics:
  EMNLP 2025}, 2025{\natexlab{b}}.

\bibitem[Wu et~al.(2025{\natexlab{c}})Wu, Ma, Ding, Li, Wang, Chen, Su, Huang,
  Zhang, Li, Zhang, Nie, and Coates]{wu2025ittakestwo}
Yihong Wu, Liheng Ma, Lei Ding, Muzhi Li, Xinyu Wang, Kejia Chen, Zhan Su,
  Chenyang Huang, Zhanguang Zhang, Derek Li, Yingxue Zhang, Jian-Yun Nie, and
  Mark Coates.
\newblock It takes two: Your {GRPO} is secretly {DPO}.
\newblock \emph{arXiv preprint arXiv:2510.00977}, 2025{\natexlab{c}}.

\bibitem[Xia et~al.(2024)Xia, Malladi, Gururangan, Arora, and
  Chen]{xia2024less}
Mengzhou Xia, Sadhika Malladi, Suchin Gururangan, Sanjeev Arora, and Danqi
  Chen.
\newblock {LESS}: Selecting influential data for targeted instruction tuning.
\newblock In \emph{Proceedings of the 41st International Conference on Machine
  Learning}, volume 235 of \emph{Proceedings of Machine Learning Research},
  pages 54104--54132, 2024.

\bibitem[Xia et~al.(2025)Xia, Yu, Dang, Yang, Wu, Tian, Chang, and
  Lin]{xia2024rethinking}
Tingyu Xia, Bowen Yu, Kai Dang, An~Yang, Yuan Wu, Yuan Tian, Yi~Chang, and
  Junyang Lin.
\newblock Rethinking data selection at scale: Random selection is almost all
  you need.
\newblock In \emph{Findings of the Association for Computational Linguistics:
  EMNLP 2025}, 2025.

\bibitem[Xie et~al.(2023{\natexlab{a}})Xie, Pham, Dong, Du, Liu, Lu, Liang, Le,
  Ma, and Yu]{xie2023doremi}
Sang~Michael Xie, Hieu Pham, Xuanyi Dong, Nan Du, Hanxiao Liu, Yifeng Lu, Percy
  Liang, Quoc~V. Le, Tengyu Ma, and Adams~Wei Yu.
\newblock {DoReMi}: Optimizing data mixtures speeds up language model
  pretraining.
\newblock In \emph{Advances in Neural Information Processing Systems},
  volume~36, pages 33535--33559, 2023{\natexlab{a}}.

\bibitem[Xie et~al.(2023{\natexlab{b}})Xie, Santurkar, Ma, and
  Liang]{xie2023dsir}
Sang~Michael Xie, Shibani Santurkar, Tengyu Ma, and Percy Liang.
\newblock Data selection for language models via importance resampling.
\newblock In \emph{Advances in Neural Information Processing Systems},
  volume~36, 2023{\natexlab{b}}.

\bibitem[Xu et~al.(2025)Xu, Guo, He, Hu, He, Bai, Chen, Wang,
  et~al.]{xu2025qwen25omni}
Jin Xu, Zhifang Guo, Jinzheng He, Hangrui Hu, Ting He, Shuai Bai, Keqin Chen,
  Jialin Wang, et~al.
\newblock {Qwen2.5-Omni} technical report.
\newblock \emph{arXiv preprint arXiv:2503.20215}, 2025.

\bibitem[Yang et~al.(2025{\natexlab{a}})Yang, Li, Yang, Zhang, Hui, Zheng, Yu,
  Gao, Huang, Lv, et~al.]{yang2025qwen3}
An~Yang, Anfeng Li, Baosong Yang, Beichen Zhang, Binyuan Hui, Bo~Zheng, Bowen
  Yu, Chang Gao, Chengen Huang, Chenxu Lv, et~al.
\newblock {Qwen3} technical report.
\newblock \emph{arXiv preprint arXiv:2505.09388}, 2025{\natexlab{a}}.

\bibitem[Yang et~al.(2025{\natexlab{b}})Yang, Liu, and Wei]{yang2025ards}
Xu~Yang, Chen Liu, and Ying Wei.
\newblock Data selection matters: Towards robust instruction tuning of large
  multimodal models.
\newblock In \emph{Advances in Neural Information Processing Systems},
  volume~38, 2025{\natexlab{b}}.

\bibitem[Yu et~al.(2025)Yu, Shen, Yue, Wu, Qin, Zhang, Li, Li, Tang, and
  Zhuang]{yu2025datatailor}
Qifan Yu, Zhebei Shen, Zhongqi Yue, Yang Wu, Bosheng Qin, Wenqiao Zhang, Yunfei
  Li, Juncheng Li, Siliang Tang, and Yueting Zhuang.
\newblock Mastering collaborative multi-modal data selection: A focus on
  informativeness, uniqueness, and representativeness.
\newblock In \emph{Proceedings of the IEEE/CVF International Conference on
  Computer Vision}, pages 155--165, 2025.

\bibitem[Yu et~al.(2024)Yu, Das, and Xiong]{yu2024mates}
Zichun Yu, Spandan Das, and Chenyan Xiong.
\newblock {MATES}: Model-aware data selection for efficient pretraining with
  data influence models.
\newblock In \emph{Advances in Neural Information Processing Systems},
  volume~37, 2024.

\bibitem[Zhang et~al.(2025{\natexlab{a}})Zhang, Li, Cheng, Hu, Yuan, Chen,
  Leng, Jiang, Zhang, Li, Jin, Zhang, Wang, Bing, and
  Zhao]{zhang2025videollama3}
Boqiang Zhang, Kehan Li, Zesen Cheng, Zhiqiang Hu, Yuqian Yuan, Guanzheng Chen,
  Sicong Leng, Yuming Jiang, Hang Zhang, Xin Li, Peng Jin, Wenqi Zhang, Fan
  Wang, Lidong Bing, and Deli Zhao.
\newblock {VideoLLaMA} 3: Frontier multimodal foundation models for image and
  video understanding.
\newblock \emph{arXiv preprint arXiv:2501.13106}, 2025{\natexlab{a}}.

\bibitem[Zhang et~al.(2025{\natexlab{b}})Zhang, Zhong, Zhang, Chai, Wang,
  Zhuang, Bai, Qiu, Cao, Fan, Yuan, Wang, and He]{zhang2025quad}
Chi Zhang, Huaping Zhong, Kuan Zhang, Chengliang Chai, Rui Wang, Xinlin Zhuang,
  Tianyi Bai, Jiantao Qiu, Lei Cao, Ju~Fan, Ye~Yuan, Guoren Wang, and Conghui
  He.
\newblock Harnessing diversity for important data selection in pretraining
  large language models.
\newblock In \emph{International Conference on Learning Representations},
  2025{\natexlab{b}}.

\bibitem[Zhang et~al.(2025{\natexlab{c}})Zhang, Qin, Pi, Zhang, Pan, and
  Zhang]{zhang2025tagcos}
Jipeng Zhang, Yaxuan Qin, Renjie Pi, Weizhong Zhang, Rui Pan, and Tong Zhang.
\newblock {TAGCOS}: Task-agnostic gradient clustered coreset selection for
  instruction tuning data.
\newblock In \emph{Findings of the Association for Computational Linguistics:
  NAACL 2025}, 2025{\natexlab{c}}.

\bibitem[Zhang et~al.(2024)Zhang, Zhai, Ma, Shen, Li, Jiang, and
  Liu]{zhang2024staff}
Xiaoyu Zhang, Juan Zhai, Shiqing Ma, Chao Shen, Tianlin Li, Weipeng Jiang, and
  Yang Liu.
\newblock Speculative coreset selection for task-specific fine-tuning.
\newblock \emph{arXiv preprint arXiv:2410.01296}, 2024.

\bibitem[Zhuang et~al.(2026)Zhuang, Li, Liu, Yang, Lu, Zou, Li, Li, Chen, Wang,
  Liu, Qian, Shi, and Razzak]{zhuang2026chips}
Xinlin Zhuang, Yichen Li, Xiwei Liu, Haolin Yang, Yifan Lu, Ziyun Zou, Yulong
  Li, Huifa Li, Dongliang Chen, Qinglei Wang, Weiyang Liu, Ying Qian, Jiangming
  Shi, and Imran Razzak.
\newblock {CHIPS}: Efficient {CLIP} adaptation via curvature-aware hybrid
  influence-based data selection.
\newblock In \emph{Proceedings of the IEEE/CVF Conference on Computer Vision
  and Pattern Recognition}, 2026.
\newblock arXiv:2511.18519.

\end{thebibliography}

\appendix
\section{Constructing corrupted negatives}\label{app:negatives}
Each reference pair (\S\ref{sec:contrast}) combines an original benchmark target with a corrupted negative that keeps the same media, prompt and output format. As illustrated in Figure~\ref{fig:negatives}, the corruption rule matches the target type:
\begin{itemize}
  \item \textbf{Multiple-choice question.} Replace the correct choice with a randomly sampled wrong option.
  \item \textbf{Coordinates, boxes and trajectories.} Randomly translate, scale or deform the ground-truth spatial target.
  \item \textbf{Recognized text.} Apply random character insertions, deletions or substitutions to the ground-truth text.
  \item \textbf{Caption.} Shuffle captions across samples, pairing each image or video with an unrelated caption.
  \item \textbf{Open answer.} Use an automated agent to rewrite the correct answer into an incorrect one.
\end{itemize}

\section{Proofs}\label{app:proofs}

\subsection{Proof of Lemma~\ref{lem:is-rate}}\label{app:proof-is}
\begin{proof}[Proof of Lemma~\ref{lem:is-rate}]
Since $L$ is differentiable at $\theta$ with gradient $q = \nabla_\theta L(\theta)$, a first-order Taylor expansion around $\theta$ in the direction $-G_i$ gives
\begin{equation*}
  L(\theta - \eta\, G_i) = L(\theta) - \eta\,\langle G_i, q\rangle + o(\eta) \qquad (\eta \to 0^+).
\end{equation*}
Rearranging for the loss reduction $L(\theta) - L(\theta - \eta\, G_i)$ and dividing by $\eta > 0$ yields
\begin{equation*}
  \frac{L(\theta) - L(\theta - \eta\, G_i)}{\eta} = \langle G_i, q\rangle + \frac{o(\eta)}{\eta}.
\end{equation*}
Taking the limit as $\eta \to 0^+$, the remainder term vanishes, giving $\lim_{\eta \to 0^+} \frac{L(\theta) - L(\theta - \eta\, G_i)}{\eta} = \langle G_i, q\rangle$. Finally, multiplying the definition of $\mathrm{IS}(i; q)$ in Equation~\eqref{eq:is} by $\lVert G_i\rVert_2 \lVert q\rVert_2$ gives $\langle G_i, q\rangle = \mathrm{IS}(i; q)\, \lVert G_i\rVert_2 \lVert q\rVert_2$.
\end{proof}

\subsection{Proof of Lemma~\ref{lem:grpo}}\label{app:proof-grpo}
This subsection proves Lemma~\ref{lem:grpo} in the notation of \S\ref{sec:contrast}: at $\theta = \theta_{\mathrm{old}}$, the GRPO objective $J$ on the reference pairs satisfies $\nabla_\theta J(\theta) = -\tfrac{c}{2}\, q_\Delta$.

Before proving the lemma, we clarify two properties of the GRPO objective $J$. First, with binary rewards $1$ and $0$, the group mean is $1/2$. The normalized advantages are therefore $\pm c$, with $c = 1$ under the population standard deviation and $c = 1/\sqrt{2}$ under the sample standard deviation. Second, GRPO normally clips each probability ratio to $[1-\varepsilon, 1+\varepsilon]$ for some $\varepsilon > 0$. At $\theta = \theta_{\mathrm{old}}$, every ratio equals $1$ and lies strictly inside this interval, so clipping is inactive and leaves the gradient unchanged.

\begin{proof}[Proof of Lemma~\ref{lem:grpo}]
By the log-derivative identity, evaluating the gradient of $\pi_\theta(a_t \mid x_m, a_{<t}) / \pi_{\theta_{\mathrm{old}}}(a_t \mid x_m, a_{<t})$ at $\theta = \theta_{\mathrm{old}}$ gives $\nabla_\theta \log \pi_\theta(a_t \mid x_m, a_{<t})$. Write $\log \pi_\theta(a \mid x_m) = \sum_{t=1}^{|a|} \log \pi_\theta(a_t \mid x_m, a_{<t})$ for the log-probability of answer $a$, so Equation~\eqref{eq:ell-m} becomes $\ell_m(a) = -\log \pi_\theta(a \mid x_m) / |a|$. Although the two answers in a pair may differ in length, $J$ normalizes each answer's token sum by its own length, $|a_m^+|$ or $|a_m^-|$. Substituting $\hat A(a_m^+) = c$ and $\hat A(a_m^-) = -c$ yields
\begin{align*}
  \nabla_\theta J(\theta)
  &= \frac{c}{2M}\sum_{m=1}^{M}\left[\frac{1}{|a_m^+|}\,\nabla_\theta \log \pi_\theta(a_m^+ \mid x_m) - \frac{1}{|a_m^-|}\,\nabla_\theta \log \pi_\theta(a_m^- \mid x_m)\right] \\
  &= \frac{c}{2M}\sum_{m=1}^{M}\Bigl[-\nabla_\theta\, \ell_m(a_m^+) + \nabla_\theta\, \ell_m(a_m^-)\Bigr]
  = -\frac{c}{2}\,(q_+ - q_-)
  = -\frac{c}{2}\, q_\Delta . \qedhere
\end{align*}
\end{proof}

This identity relies on GRPO's per-answer length normalization, which matches the mean over trainable tokens in $\ell_m$. Without the $1/|a|$ factor in $J$, the gradient becomes
\begin{equation*}
  \frac{c}{2M}\sum_{m=1}^{M}\Bigl[\nabla_\theta \log \pi_\theta(a_m^+ \mid x_m) - \nabla_\theta \log \pi_\theta(a_m^- \mid x_m)\Bigr]
  = -\frac{c}{2M}\sum_{m=1}^{M}\Bigl[\,|a_m^+|\, \nabla_\theta\, \ell_m(a_m^+) - |a_m^-|\, \nabla_\theta\, \ell_m(a_m^-)\Bigr].
\end{equation*}
Because each answer is then weighted by its length, this expression reduces to a multiple of $q_\Delta$ only when all answers have equal length.

\section{Setup details}\label{app:setup}
This appendix records the hyperparameters, data partitions, scoring settings and evaluation details behind \S\ref{sec:setup}.

\para{Training recipe.} Every midtraining run of our model shares the optimizer and constant learning-rate settings in Table~\ref{tab:hparams}. Each training sequence concatenates whole samples.

\begin{table}[h]
\centering\small
\caption{Midtraining and scoring settings for our model. Every compared run shares the midtraining settings. The language-model learning rate comes from the training configuration, and the visual-adaptor and audio-tower rates are verified from the training logs. The scoring rows specify how candidate samples are processed during gradient computation.}\label{tab:hparams}
\begin{tabular}{@{}lll@{}}
\toprule
Stage & Setting & Value \\
\midrule
Midtraining & Optimizer & AdamW \\
 & Learning rate, language model & $2\times10^{-5}$ \\
 & Learning rate, visual adaptor (trainable part) & $5\times10^{-5}$ \\
 & Learning rate, audio tower & $1\times10^{-5}$ \\
 & Warmup & none \\
 & Decay & none \\
 & Batch size & 256 \\
 & Sequence length & 262144 \\
 & Vision encoder & frozen \\
\midrule
Scoring & Sequence length & up to 32,768 positions \\
 & Image patch size & $16\times16$ pixels \\
 & Video frame rate & 2 frames per second \\
 & Video frames & 2 to 240 \\
 & Video pixel limit & 942,080 \\
 & Audio input & mel spectrogram \\
 & Audio length & up to 512 seconds \\
\bottomrule
\end{tabular}
\end{table}

\para{Domains, tasks and buckets.} To organize the analysis, we distinguish tasks, domains and task-category buckets. Each \emph{task} reflects the role of the target: caption targets describe the media, whereas question-answering (QA) targets respond to an instruction. Crossing task with modality (image, video without audio, or video with audio) defines the six \emph{domains} in Appendix~\ref{app:labels}. OCR includes text transcription and rendered problem text, and its samples belong to Image QA. STEM combines diagram descriptions and knowledge QA, so this bucket spans both image domains. Empty-prompt web text belongs to neither image domain. The filter ranks eight of the nine image task-category buckets and subsamples empty-prompt web text at random to the same quarter. Table~\ref{tab:categories} lists all nine categories and gives their image tasks.

\para{Scoring checkpoint and data partitions.} For our model, the scoring checkpoint is the starting checkpoint that ends multimodal pretraining (\S\ref{sec:setup}). The midtraining recipe splits the data into partition~A (image and video samples eligible for scoring) and partition~B (the remaining text, audio and image samples). Table~\ref{tab:counts} breaks down sample and token counts across both partitions. Partition~A contains about 329 billion planned tokens, from which we scored a 10.00-billion-token subset within our scoring budget. Among the scored samples, 40,597 interleaved-image samples were left unranked and kept by random subsampling. Keeping a quarter of partition~A yields 2.50 billion tokens for the Filtered arm. To preserve the recipe's 0.824 token ratio between partitions~B and~A, partition~B contributes 8.24 billion tokens to the 18.24-billion-token pool and 2.06 billion randomly subsampled tokens to the Filtered arm's 4.56 billion tokens (Table~\ref{tab:arms}). The token count of the standard continuation is not available, so its checkpoints are reported by update count alone.

\begin{table}[h]
\centering\small
\caption{Sample and model-input token counts for our model's midtraining data across partitions~A and~B. Only the image data inside partition~A is filtered, keeping a quarter of each ranked bucket's model-input tokens. The kept row of partition~A therefore combines those filtered image samples with samples subsampled at random from the rest of partition~A. Adding partition~B's random quarter (2.06B) gives the Filtered arm's 4.56B total in Table~\ref{tab:arms}.}\label{tab:counts}
\begin{tabular}{@{}lrr@{}}
\toprule
Subset & Samples & Tokens \\
\midrule
Partition A, planned by the recipe & --- & $\approx$329B \\
Partition A, scored & 1,775,738 & 10.00B \\
Partition A, kept for the Filtered arm & 441,899 & 2.50B \\
Partition B, sampled at random & 4,259,039 & 2.06B \\
\bottomrule
\end{tabular}
\end{table}

\para{Scoring computation.} We compute one gradient per candidate sample at the scoring checkpoint under the input settings of Table~\ref{tab:hparams}. Model parameters and AdamW optimizer states are loaded directly from the training checkpoint, while the exported model directory supplies only the configuration, processor and tokenizer. Every candidate sample is scored once to obtain a single influence score, independent of the mixture's training sampling weights.

\para{Ranking rule.} Task categories are assigned by rules on the source dataset and prompt, following the per-category study behind Table~\ref{tab:categories}. Within each ranked task-category bucket, image samples are ranked by their influence score $\mathrm{IS}(i; q_\Delta)$. The filter keeps whole samples in ranked order until the cumulative token count comes closest to a quarter of that bucket's scored model-input tokens. Ties in influence score are broken by a fixed random priority.

\para{Reference pairs.} Image samples are scored against a single reference of 4,324 image pairs, keeping influence scores comparable across all image data. Video samples are scored against a pooled reference of 5,706 pairs that combines those 4,324 image pairs with 723 video-only pairs and 659 audio-video pairs. In both cases, every pair carries equal weight $1/M$ in the reference gradients of \S\ref{sec:contrast}.

\para{Evaluation protocol.} Every image benchmark is evaluated with five in-context examples, and Table~\ref{tab:control} omits the \texttt{\_5shot} suffix from benchmark names for brevity. Both the Filtered and Unfiltered arms are compared on full benchmark splits throughout, and Table~\ref{tab:control} reports per-benchmark scores.

\section{Supporting analyses of the training result}\label{app:training}
\para{Curve fits for the efficiency comparison.} Both curves in Figure~\ref{fig:teaser}a fit the eight-category mean score $y(u)$ over optimizer updates $u$ with the saturating power law
\begin{equation*}
  y(u) = y_\infty - A\,(1 + u/\tau)^{-b}.
\end{equation*}
On the five Unfiltered checkpoints (Start and 40, 60, 100 and 300 updates), we compare this form against five alternatives and select the power law as the plotted curve because it achieves the lowest root-mean-square (RMS) residual ($0.078$) among the parametric forms. Forms with RMS residual at most $0.15$ points are accepted and define the grey band in Figure~\ref{fig:teaser}a (90 to 103 updates) for crossing the 60-update Filtered score ($60.42$). The Filtered curve is fitted to four checkpoints (Start, 20, 40 and 60 updates) with $b \le 10$ (where the fit saturates the bound) and is plotted only through 60 updates without affecting the crossing estimate. Table~\ref{tab:curve-fits} lists all fitted forms, parameters, residuals and crossing estimates.

\begin{table}[h]
\centering\small
\caption{Fitted curves behind Figure~\ref{fig:teaser}a. Unfiltered forms are fitted to five checkpoints (Start, 40, 60, 100 and 300 updates); forms with RMS residual $\le 0.15$ (marked ``yes'') define the 90--103 update crossing band. The Filtered power law is fitted to four checkpoints (Start, 20, 40 and 60 updates) with $b \le 10$ and hits the bound.}\label{tab:curve-fits}
\setlength{\tabcolsep}{4pt}
\begin{tabular}{@{}llllrr c@{}}
\toprule
Arm & Functional form & Formula & Fitted parameters & RMS & Crossing & Kept \\
\midrule
Unfiltered & Power law$^\dagger$ & $y_\infty - A(1+u/\tau)^{-b}$ & $60.86,\ 8.30,\ 69.66,\ 3.24$ & 0.078 & 103.3 & yes \\
 & Saturating exp. & $y_\infty - A\,e^{-u/\tau}$ & $60.71,\ 8.14,\ 27.09$ & 0.121 & 90.2 & yes \\
 & Piecewise linear & bracketing points & --- & 0.000 & 96.8 & yes \\
 & Quadratic in $\log$ & $c_0 + c_1\ell + c_2\ell^2$ & $52.54,\ 2.41,\ -0.16$ & 0.189 & 139.9 & no \\
 & Shifted log & $a + b\log(u+c)$ & $56.06,\ 0.87,\ 0.017$ & 0.245 & 153.9 & no \\
 & Linear in $\log$ & $c_0 + c_1\ell$ & $52.89,\ 1.54$ & 0.538 & 130.3 & no \\
\midrule
Filtered & Power law$^\dagger$ & $y_\infty - A(1+u/\tau)^{-b}$ & $60.82,\ 8.27,\ 148.98,\ 10.0^*$ & 0.117 & --- & --- \\
\bottomrule
\end{tabular}

\smallskip
{\footnotesize Here $\ell = \log(1+u)$, $^\dagger$ marks curves plotted in Figure~\ref{fig:teaser}a, and $^*$ marks a parameter at its upper bound.}
\end{table}

\para{Training loss by modality.} Among overall, image, text and audio training losses, image loss alone separates the two arms. We test each arm-level ratio over updates 21--63 using a paired permutation test with 200,000 random swaps of arm labels across updates. After the first 20 updates, the Unfiltered arm's mean image loss is 1.130 versus 1.027 for the Filtered arm (ratio 1.10). The Unfiltered arm has higher image loss on 93\% of updates, and none of the 200,000 swaps matches the observed ratio. By contrast, overall loss is nearly identical (0.875 versus 0.871, ratio 1.004, $p = 0.66$), with a median ratio of 1.00 (95\% block-bootstrap interval $[0.98, 1.03]$). Text loss (ratio 1.01, $p = 0.64$) and audio loss (ratio 1.00, $p = 0.21$) likewise show no separation.

\para{Gradient-norm ratio.} Over updates 21--63, the Unfiltered arm's median logged gradient norm is $1.25\times$ the Filtered arm's (95\% block-bootstrap interval $[1.03, 1.48]$), and shifting the window start gives similar ratios ($1.23$--$1.28\times$). By contrast, upper-tail spikes are not statistically separated in these single runs (paired swap test on the maximum, $p = 0.50$). Component-level norms for the visual adaptor and audio tower match closely between arms (median ratios near $1.0$), so the reduction appears in the overall logged gradient norm alone.

\section{Judge-label correlations}\label{app:labels}
This appendix expands the judge-label analysis of Figure~\ref{fig:judges}, covering per-domain correlations and image task categories. As defined in Appendix~\ref{app:setup}, the two image domains group image samples by task.

\para{Judge labelling.} We scored 5,666 midtraining samples at the scoring checkpoint (1,666 image, 2,000 video without audio and 2,000 audio-video). Independent external judge models graded each sample on a 0, 0.5 or 1 scale along three axes: target correctness, target completeness and task validity. Image samples were graded by five judges and video samples by three. A sample's score on an axis is the mean across judges, computed only when every judge returns a valid grade. Table~\ref{tab:spearman} lists the per-domain rank correlations behind Figure~\ref{fig:judges}, and Table~\ref{tab:categories} lists the per-category correlations behind Figure~\ref{fig:buckets}.

\para{Why pooling weakens correlations.} Categories differ in both baseline influence scores and baseline correctness, so a pooled correlation combines within-category ranking with differences between categories. Across the eight ranked buckets, converting both IS and correctness to within-category percentile ranks gives a pooled Spearman correlation of $+0.151$. Their image-wide Spearman correlation is $+0.072$. Category boundaries also affect the strength of the signal. The merged OCR and STEM buckets have correlations of $+0.082$ and $+0.050$, respectively, and both intervals include zero (Table~\ref{tab:categories}).

\begin{table}[h]
\centering\small
\caption{Spearman rank correlation between our model's $\mathrm{IS}(i; q_\Delta)$ and mean judge score at the scoring checkpoint. Parentheses show the number of samples with valid judge means, and $p$ is two-sided and uncorrected. Validity is undefined when every sample scores 1 and sits near its ceiling elsewhere (with only one sample below 1 for video caption without audio). Image rows group samples by task, including OCR in Image QA and omitting the 74 empty-prompt web-text samples.}\label{tab:spearman}
\begin{tabular}{@{}lrrrr@{}}
\toprule
Domain & Correctness ($n$) & $p$ & Completeness & Validity \\
\midrule
Image QA & $+0.062$ (1,243) & $2.9\times10^{-2}$ & $+0.061$ & $-0.011$ \\
Image caption & $+0.243$ (338) & $6.5\times10^{-6}$ & $+0.216$ & $+0.032$ \\
Video QA, no audio & $+0.208$ (951) & $8.9\times10^{-11}$ & $+0.087$ & $+0.030$ \\
Video caption, no audio & $+0.212$ (997) & $1.5\times10^{-11}$ & $+0.082$ & $-0.053$ \\
Video QA, with audio & $+0.145$ (996) & $4.1\times10^{-6}$ & $+0.132$ & $+0.062$ \\
Video caption, with audio & $+0.152$ (1,000) & $1.4\times10^{-6}$ & $+0.123$ & undefined \\
\bottomrule
\end{tabular}
\end{table}

\begin{table}[h]
\centering\small
\caption{Spearman rank correlation $\rho$ between our model's $\mathrm{IS}(i; q_\Delta)$ and mean judged correctness inside each image task category, providing the breakdown behind Figure~\ref{fig:buckets}. Categories are ordered by decreasing $\rho$ within each content group; multi-category groups report their pooled correlation in the header. Intervals are 95\% percentile bootstrap intervals over samples. The Ranked column marks whether the filter ranks the category by influence score (``yes'') or subsamples it at random (``no''). Task gives each category's image tasks in Figure~\ref{fig:judges}; STEM contains both Caption and QA samples, and ``--'' marks an unassigned task. Here $n$ is the category sample count, and $\rho$ uses the 1,637 of 1,666 samples with valid correctness means. Abbreviations: OCR (optical character recognition), VQA (visual question answering), STEM (science, technology, engineering and mathematics).}\label{tab:categories}
\setlength{\tabcolsep}{5pt}
\begin{tabular}{@{}llrrr c@{}}
\toprule
Category & Task & $n$ & $\rho$ & 95\% interval & Ranked \\
\midrule
\multicolumn{6}{@{}l}{\itshape OCR} \\
\quad OCR & QA & 458 & $+0.082$ & $[-0.031, +0.190]$ & yes \\
\addlinespace[2pt]
\multicolumn{6}{@{}l}{\itshape Table} \\
\quad Charts \& documents & QA & 142 & $+0.363$ & $[+0.190, +0.508]$ & yes \\
\addlinespace[2pt]
\multicolumn{2}{@{}l}{\itshape Web \& knowledge, pooled} & 405 & $+0.220$ & $[+0.121, +0.317]$ & \\
\quad Caption & Caption & 90 & $+0.303$ & $[+0.092, +0.500]$ & yes \\
\quad General VQA & QA & 241 & $+0.140$ & $[+0.008, +0.261]$ & yes \\
\quad Empty-prompt web text & -- & 74 & $-0.015$ & $[-0.279, +0.255]$ & no \\
\addlinespace[2pt]
\multicolumn{6}{@{}l}{\itshape Grounding} \\
\quad Grounding & QA & 136 & $+0.192$ & $[+0.027, +0.336]$ & yes \\
\addlinespace[2pt]
\multicolumn{2}{@{}l}{\itshape STEM, pooled} & 392 & $+0.060$ & $[-0.047, +0.168]$ & \\
\quad Synthetic math figures & QA & 35 & $+0.135$ & $[-0.219, +0.468]$ & yes \\
\quad STEM & Caption, QA & 357 & $+0.050$ & $[-0.057, +0.155]$ & yes \\
\addlinespace[2pt]
\multicolumn{6}{@{}l}{\itshape Other} \\
\quad Dense captions & Caption & 133 & $+0.236$ & $[+0.065, +0.391]$ & yes \\
\bottomrule
\end{tabular}
\end{table}

\section{Content-group correlations across checkpoints}\label{app:content-matrix}
Across checkpoints C1--C5 in Figure~\ref{fig:content-spectrum}, we hold fixed the candidate samples, judge grades, reference pairs and bucket assignments. The matrix includes all nine buckets in Figure~\ref{fig:buckets}, averaging one bucket for OCR, Table, Grounding and Other, two for STEM, and three for Web \& knowledge. Correlations for merged OCR and STEM are recomputed from their pooled samples at each checkpoint. OCR fluctuates around zero ($-0.025$ to $+0.067$), while the broad content-group profile remains similar. Dropping the unranked empty-prompt web-text bucket changes only the Web \& knowledge row, raising its values to 0.29--0.32 across C1--C5.

\para{Scope and caveats.} Two caveats apply to Figure~\ref{fig:content-spectrum}. First, this multi-checkpoint study uses scores from earlier scoring runs that differ slightly from the final scoring run reported elsewhere in the paper, and checkpoint C1 also used a different scoring implementation from C2--C5. Second, we report point estimates without group-level confidence intervals, and we did not run downstream midtraining experiments filtered with scores from these midtraining checkpoints.

\section{Wrong-label AUC on the dense model}\label{app:auc}
This appendix details the audit data, composite references, AUC definition and paired bootstrap behind Table~\ref{tab:auc} and \S\ref{sec:eightb}.

\para{Audited samples.} To evaluate wrong-label detection on the dense model, we audited 6,208 image-text samples drawn from eight subsets of its multimodal pretraining data (chart, grounding, GUI, knowledge, OCR, reasoning, STEM and web). Two judge models graded each sample's target independently, with disagreements resolved by a third adjudicator. Each sample received one of five final labels:
\begin{itemize}
  \item \textbf{Clean.} The target accurately answers the prompt from the image.
  \item \textbf{Wrong label.} The target contradicts the image.
  \item \textbf{Underspecified.} The prompt admits no unique answer.
  \item \textbf{Not in image.} The target is correct, though it cannot be derived from the image alone.
  \item \textbf{Degenerate.} The target is empty, truncated, boilerplate or repeats the prompt.
\end{itemize}
For each subset $d$, let $\mathcal{C}_d$ denote the clean samples and $\mathcal{W}_d$ the wrong-label samples. The AUC compares $\mathcal{C}_d$ against $\mathcal{W}_d$, omitting samples with the other three labels, unlabelled samples and samples from sources flagged as corrupted during export. This leaves 4,924 audited samples (3,966 clean and 958 wrong-label; Table~\ref{tab:auc-counts}).

\begin{table}[h]
\centering\small
\caption{Audited samples behind Table~\ref{tab:auc} across the eight subsets of the dense model's multimodal pretraining data. Scored counts all samples with an influence score; clean and wrong-label give the counts compared by the AUC.}\label{tab:auc-counts}
\begin{tabular}{@{}lrrrrrrrr|r@{}}
\toprule
Samples & chart & grounding & GUI & knowledge & OCR & reasoning & STEM & web & total \\
\midrule
Scored & 792 & 776 & 744 & 760 & 768 & 800 & 776 & 792 & 6,208 \\
Clean, $|\mathcal{C}_d|$ & 559 & 634 & 501 & 331 & 614 & 477 & 507 & 343 & 3,966 \\
Wrong label, $|\mathcal{W}_d|$ & 133 & 86 & 190 & 28 & 118 & 234 & 116 & 53 & 958 \\
\bottomrule
\end{tabular}
\end{table}

\para{Composite reference construction.} Each row of Table~\ref{tab:auc} scores every subset against a composite reference built with the same weighting rule from six task-specific reference sets. These six sets partition the dense model's reference pairs by benchmark task: grounding; OCR and documents; recognition and general VQA; STEM reasoning; tables, charts and diagrams; and the remaining benchmarks. For each set $k$, we compute the reference gradients $q_{+,k}$, $q_{-,k}$ and $q_{\Delta,k} = q_{+,k} - q_{-,k}$ (\S\ref{sec:contrast}) on set $k$ alone, where $n_k \in [684, 800]$ is the number of corrupted negatives in set $k$. Subset $d$ combines a task-matched collection $\mathcal{K}_d$ of these sets. For GUI and OCR, $\mathcal{K}_d$ contains the OCR-and-documents set and the tables-charts-and-diagrams set; for the other six subsets, $\mathcal{K}_d$ includes all six sets. Each set gradient is normalized to unit length and weighted by $n_k$,
\begin{equation}\label{eq:composite}
  \bar q_{\Delta,d} = \frac{1}{N_d}\sum_{k \in \mathcal{K}_d} n_k\, \frac{q_{\Delta,k}}{\lVert q_{\Delta,k}\rVert_2}, \qquad
  \bar q_{+,d} = \frac{1}{N_d}\sum_{k \in \mathcal{K}_d} n_k\, \frac{q_{+,k}}{\lVert q_{+,k}\rVert_2}, \qquad
  N_d = \sum_{k \in \mathcal{K}_d} n_k .
\end{equation}
In Table~\ref{tab:auc}, the $q_\Delta$ row scores sample $i$ of subset $d$ by $\mathrm{IS}(i; \bar q_{\Delta,d})$ and the $q_+$ row scores it by $\mathrm{IS}(i; \bar q_{+,d})$ via Equation~\eqref{eq:is}, using AdamW-scaled gradients $G_i$ at the dense model's scoring checkpoint. Both rows share identical samples, set collections $\mathcal{K}_d$ and weights $n_k$, differing only in whether they combine $q_{\Delta,k}$ or $q_{+,k}$. Because IS is a cosine similarity, the factor $1/N_d$ cancels out.

\para{AUC definition and mean over subsets.} Within subset $d$, the ROC-AUC for reference $\bar q_d \in \{\bar q_{\Delta,d}, \bar q_{+,d}\}$ is the probability that a randomly drawn clean sample outscores a randomly drawn wrong-label sample, counting ties as half:
\begin{equation}\label{eq:auc}
  \mathrm{AUC}_d = \frac{1}{|\mathcal{C}_d|\,|\mathcal{W}_d|}\sum_{i \in \mathcal{C}_d}\sum_{j \in \mathcal{W}_d} \kappa\bigl(\mathrm{IS}(i; \bar q_d) - \mathrm{IS}(j; \bar q_d)\bigr),
  \qquad
  \kappa(x) = \begin{cases} 1, & x > 0,\\ 1/2, & x = 0,\\ 0, & x < 0. \end{cases}
\end{equation}
Equivalently, $\mathrm{AUC}_d$ equals the normalized Mann--Whitney $U$ statistic over $\mathcal{C}_d \cup \mathcal{W}_d$, where 0.5 corresponds to chance. Table~\ref{tab:auc} and \S\ref{sec:eightb} summarize the eight subsets using their equal-weight mean,
\begin{equation*}
  \overline{\mathrm{AUC}} = \frac{1}{8}\sum_{d} \mathrm{AUC}_d ,
\end{equation*}
which compares clean and wrong-label samples strictly within each subset and weights all subsets equally regardless of size.

\para{Paired bootstrap intervals.} To quantify uncertainty on Table~\ref{tab:auc}, we compute confidence intervals via a paired bootstrap stratified by subset. In each of 100,000 resamples, we draw $|\mathcal{C}_d| + |\mathcal{W}_d|$ samples with replacement from each subset $d$ (preserving labels) and recompute every $\mathrm{AUC}_d$ and $\overline{\mathrm{AUC}}$ for both references on the same resample. Taking the 2.5th and 97.5th percentiles yields 95\% intervals of $[0.559, 0.611]$ for $q_\Delta$ and $[0.443, 0.491]$ for $q_+$. The paired mean-AUC gain ($q_\Delta$ minus $q_+$) is $+0.119$ before rounding (95\% interval $[+0.082, +0.155]$), and every resample gives a strictly positive difference. Because knowledge and web have the fewest wrong-label samples (28 and 53), their subset AUCs carry the largest sampling variance.

\section{Additional related work}\label{app:related-work}
This appendix supplements Section~2 with broader background on multimodal midtraining, curvature-based training-data attribution, and non-gradient data selection methods.

\para{Multimodal midtraining and web-scale data curation.}
Recent large multimodal models adopt multi-stage training schedules that insert a focused high-quality stage after main pretraining to sharpen visual understanding and grounding~\citep{wang2024qwen2vl,xu2025qwen25omni,kimi2025kimivl,li2024llavaonevision}. Parallel language-model recipes formalize this intermediate phase as midtraining or late-stage annealing on curated data to boost target-task performance~\citep{hu2024minicpm,olmo2025olmo2,mo2025midtrainingsurvey,tu2025midtrainingsurvey}. Across vision-language model reports, data quality and task balance consistently prove critical~\citep{dai2024nvlm,chen2024internvl25,tong2024cambrian}. For web-scale image-text pretraining of contrastive encoders, DataComp benchmarks filtering rules on raw image-caption pools~\citep{gadre2023datacomp} and Data Filtering Networks train dedicated scorers~\citep{fang2024dfn}, complemented by semantic deduplication in SemDeDup~\citep{abbas2023semdedup} and diversity--difficulty pruning in D2 Pruning~\citep{maharana2023d2pruning}.

\para{Curvature-based attribution and proxy gradient selectors.}
Classical influence functions approximate leave-one-out effects via gradients and inverse-Hessian-vector products~\citep{koh2017influence}. Later work scales curvature-based attribution to large neural networks using Kronecker-factored approximations~\citep{grosse2023studying}, linearized random projections in TRAK~\citep{park2023trak}, closed-form low-rank updates in DataInf~\citep{kwon2024datainf}, and low-rank gradient projection in LoGra~\citep{choe2025logra}. First-order alternatives avoid Hessian inversion by accumulating gradient inner products across checkpoints in TracIn~\citep{pruthi2020tracin}, pruning with early-training gradient norms in DataDiet~\citep{paul2021datadiet}, or computing In-Run Data Shapley values via ghost gradient products in a single training run~\citep{wang2025inrun}, including extensions to Adam's adaptive dynamics~\citep{ding2026inrunadam}. Additional gradient-based selectors reduce scoring cost through smaller proxy models in STAFF~\citep{zhang2024staff} or cluster sample gradients for task-agnostic coreset selection in TAGCOS~\citep{zhang2025tagcos}.

\para{Non-gradient LLM and multimodal data selection.}
Beyond direct gradient matching, language-model data selection includes distribution matching with hashed n-grams in DSIR~\citep{xie2023dsir}, learned quality ratings in QuRating~\citep{wettig2024qurating}, predictive compression-based scoring in PreSelect~\citep{shum2025preselect}, token-level excess-loss selection in RHO-1~\citep{lin2024rho1}, datamodels in DsDm~\citep{engstrom2024dsdm}, and surrogate influence models in MATES~\citep{yu2024mates}; large-scale evaluations also highlight that many scalar and similarity-based selectors struggle to outperform random sampling at million-sample scale~\citep{engstrom2024dsdm,xia2024rethinking,ivison2025largescale}. In visual instruction tuning, additional non-gradient methods include co-trained difficulty filtering in Self-Filter~\citep{chen2024selffilter}, pre-instruction image filtering in PreSel~\citep{safaei2025presel}, multi-axis scoring in DataTailor~\citep{yu2025datatailor}, and perturbation-based robustness selection in ARDS~\citep{yang2025ards}.

\end{document}